\documentclass[twoside,11pt]{article}

\usepackage{jmlr2e}
\usepackage{xcolor}
\usepackage{doi}
\usepackage{amsmath}
\usepackage{booktabs}
\usepackage{enumitem}
\usepackage{url}  
\usepackage{tcolorbox}
\usepackage{enumitem}
\usepackage{tablefootnote}
\usepackage{xspace}

\newcommand{\tablenote}[1]{\begin{list}{$^\dagger$}{\settowidth{\labelwidth}{$^\dagger$}\setlength{\leftmargin}{\labelwidth}\addtolength{\leftmargin}{\labelsep}\setlength{\topsep}{0.3em}}\item \leftskip=0pt \rightskip=0pt \parfillskip=0pt plus 1fil #1\end{list}}
\newcommand{\dsAdult}{Adult-Text\xspace}
\newcommand{\dsAirbnb}{Airbnb\xspace}
\newcommand{\dsComplaint}{CFPB Complaints\xspace}
\newcommand{\dsJobs}{Fake Jobs\xspace}
\newcommand{\dsKick}{Kickstarter\xspace}
\newcommand{\dsNetflix}{Netflix\xspace}
\newcommand{\dsSpotify}{Spotify\xspace}
\newcommand{\dsEnglish}{English Teaching\xspace}
\newcommand{\dsStudent}{Student Satisfaction\xspace}

\newcommand{\Gfl}{Flash\xspace}
\newcommand{\Pro}{Argon\xspace}
\newcommand{\GPT}{Luna\xspace}
\newcommand{\Qfourteen}{Q-14B\xspace}
\newcommand{\Qseven}{Q-7B\xspace}
\newcommand{\GflFull}{Gemini 3.1 Flash-Lite\xspace}
\newcommand{\ProFull}{Gemini 4 Argon\xspace}
\newcommand{\GPTFull}{GPT-6 Luna\xspace}
\newcommand{\QfourteenFull}{Qwen2.5-14B-Instruct\xspace}
\newcommand{\QsevenFull}{Qwen2.5-7B-Instruct\xspace}

\usepackage{lastpage}

\ShortHeadings{NIFTSy: Private Tabular Synthesis with LLM Text}{Díaz Ramos, Basu Mallick, Luzi, and Baraniuk}
\firstpageno{1}

\begin{document}

\title{NIFTSy: Combining Private Tabular Synthesis with\\ Context-Aware Language Model-Generated Text}

\author{\name Gabriel D\'iaz Ramos \email gd27@rice.edu \\
       \addr Department of Electrical and Computer Engineering\\
       Rice University, 6100 Main Street, Houston, TX 77005, USA
       \AND
       \name Debshila Basu Mallick \email debshila@rice.edu \\
       \addr SafeInsights\\
       Rice University, 6100 Main Street, Houston, TX 77005, USA
       \AND
       \name Lorenzo Luzi \email ll65@rice.edu \\
       \addr Department of Statistics\\
       Rice University, 6100 Main Street, Houston, TX 77005, USA
       \AND
       \name Richard G. Baraniuk \email richb@rice.edu \\
       \addr  Department of Electrical and Computer Engineering\\
       Rice University, 6100 Main Street, Houston, TX 77005, USA}

\editor{}

\maketitle

\begin{abstract}
Synthesizing tabular data sets with structured columns (numerical and categorical) alongside free-text columns (unconstrained-length text) presents challenges in fidelity, privacy, and computational and monetary cost. Privacy risks often restrict sharing or analysis of such data. Existing large language model (LLM)-based approaches do not resolve these risks, exposing sensitive records during training or inference, and are themselves suboptimal for structured-data generation. We introduce Neighborhood-Informed Free-text Tabular Synthesis (NIFTSy), a privacy-aware, training-free, modular framework that separates structured synthesis from free-text generation. A differentially private non-parametric Gaussian copula generates structured columns independently, while an LLM module synthesizes free text using retrieved examples that serve as few-shot context, shaping length, vocabulary, style, and content without fine-tuning on each data set or accessing sensitive records. NIFTSy supports the generation of diverse free-text column types with the use of local or hosted LLMs. Across nine data sets, NIFTSy generally achieves higher structured fidelity than the evaluated fine-tuned LLM baseline. Retrieved examples outperform random and no examples in distribution and consistency with the structured attributes. Our evaluation reveals trade-offs across metrics and substantial variation among LLM judges, highlighting the need for complementary measures and multiple judges to assess synthetic-data quality.
\end{abstract}


\section{Introduction}
\label{sec:intro}

\begin{figure}[!t]
    \centering
    \includegraphics[width=0.98\linewidth]{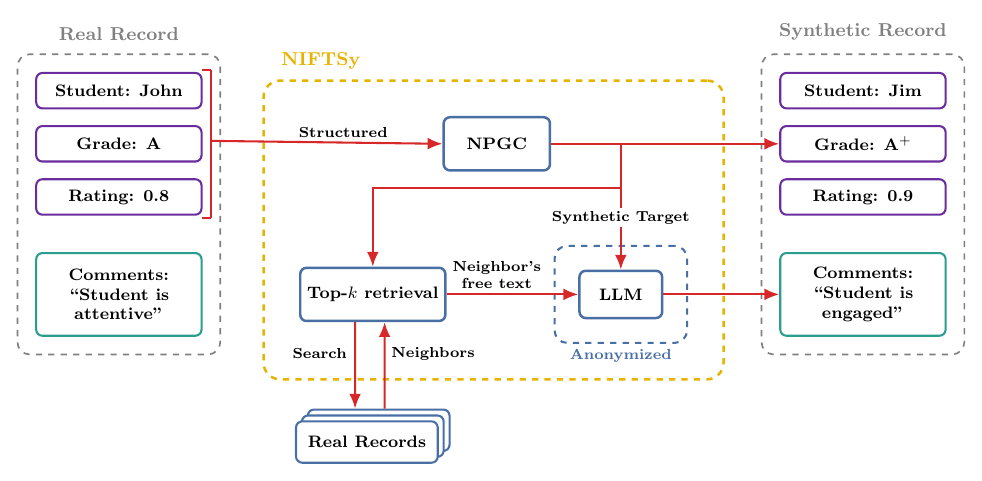}
    \caption{\textbf{Overview of NIFTSy.} Each record contains structured attributes, such as categorical or numerical values, and free-text fields. The non-parametric Gaussian copula (NPGC) first generates a synthetic set of structured attributes, forming a synthetic profile. Top-$k$ retrieval uses this profile to identify the $k$ most similar real records and retrieves only their free text. A large language model (LLM) then receives the synthetic profile and the retrieved free-text examples and generates the synthetic free-text field. The LLM receives neither the private structured data set nor the complete real records. NIFTSy keeps structured synthesis and free-text generation separate, enabling the LLM to be interchangeable. ``Anonymized'' means that the LLM receives no complete real record, assuming the retrieved free text contains no identifying information.}
    \label{fig:overview}
\end{figure}

Many data sets contain both structured columns, such as numerical and categorical ones, and free-text columns that store unrestricted natural language. Sharing or analyzing these data sets directly is often restricted by privacy risks and regulatory requirements, such as GDPR~\citep{eugdpr2016}, HIPAA~\citep{hipaa2013}, and FERPA~\citep{ferpa1974}. Generating synthetic versions of these data sets offers an alternative for data sharing. Synthesizing structured and free-text columns creates different privacy risks: structured columns can reveal individuals through recognizable combinations of attributes or quasi-identifiers~\citep{sweeney2002k, narayanan2008robust}, while free-text columns can reveal sensitive or private information through memorized phrases or near-verbatim reproduction by LLMs~\citep{carlini2021extracting, carlini2023quantifying, nasr2023scalable}. Existing LLM-based tabular synthesizers treat an entire row as a single sequence, relying on a single model to generate both structured values and free text, thereby reintroducing both risks at once. Such methods typically serialize complete records, train or prompt an LLM directly on the real data, and sample synthetic rows from the resulting model~\citep{borisov2023language,tan2024llmsurvey}. Despite these privacy concerns, LLMs have enabled major advances in text generation~\citep{zhao2026llmsurvey} and are increasingly used for synthetic tabular data generation~\citep{solatorio2023realtabformer}, yet fine-tuned LLMs struggle to capture the dependencies among structured columns~\citep{xu2024llmbad}. Even when restricted to generating free text alone, prompting an LLM does not guarantee that the output matches the expected length, vocabulary, or style of a specific record, and LLM-generated text is measurably less lexically and syntactically diverse than human-written text~\citep{guo2025linguisticdiversity,shaib2024templates}. LLMs also continue to develop rapidly~\citep{chang2024evalsurvey}, with new frontier and open-source models released frequently, so methods that require fine-tuning a specific model for each data set are costly to maintain, quickly become outdated, and do not generalize across data sets or deployments.

We propose \textbf{NIFTSy} (Neighborhood-Informed Free-text Tabular Synthesis), a privacy-aware, training-free, modular framework that synthesizes structured and free-text columns separately. In the first stage, a differentially private non-parametric Gaussian copula (NPGC)~\citep{npgc2026} efficiently generates the structured rows independently of the LLM. In the second stage, each synthetic row is paired with similar real records, from which only the free-text fields serve as few-shot context for generating a new synthetic text field~\citep{brown2020fewshot}, limiting the information exposed to the LLM. NIFTSy, therefore, bridges the gap between tabular synthesizers, which do not generate free text, and LLM-based approaches that inadequately synthesize complete records. At the same time, because the context provided to an LLM changes its behavior~\citep{brown2020fewshot,hatchett2026context}, generation is guided not only toward semantically plausible content but also toward the expected length, vocabulary, and style of that record, without the LLM ever receiving an entire real record. This retrieval-conditioned procedure is general: the same mechanism produces synthetic free text across different free-text column types, from short titles to open-ended narratives, without requiring column-specific prompts or models. NIFTSy is similarly flexible in its choice of LLM: because it requires no training on each data set and treats the LLM as an upgradable, replaceable component, newer models can be easily incorporated as they emerge without modifying the framework.

In practice, this flexibility enables NIFTSy to span both hosted and local LLMs: in our experiments, we use \GflFull (\Gfl)~\citep{gemini2026flashlite} and \GPTFull (\GPT)~\citep{openai2026gpt6luna} as hosted models, and \QfourteenFull (\Qfourteen)~\citep{qwen2_5technicalreport2024} as a local model, though NIFTSy can equally use other hosted or local LLMs, such as Llama~\citep{llama4technicalreport2025} or Mistral~\citep{mistral7b2023}, served locally through vLLM~\citep{kwon2023vllm}. Local deployment keeps the structured data, retrieval indices, and LLM on the same machine and avoids sending retrieved text to a third-party provider, making it suitable for ultra-sensitive data sets. Hosted APIs provide convenient access to frontier models and higher request concurrency, at the cost of processing prompts through an external provider. NIFTSy's independent row-wise text generation is naturally parallelizable, which hosted deployment can exploit through concurrent requests and local deployment can exploit through batched inference. To get a sense of NIFTSy's runtime and monetary cost, generating $5{,}500$ free-text entries for $500$-row samples of six data sets took $2.1$ minutes with \Gfl as the LLM, at a monetary cost of \$1.50.

We evaluate NIFTSy using multiple complementary measures of fidelity, distinguishability, utility, and privacy, and report them in a consistent format~\citep{ghosh2026evalcards}, because no single metric captures these properties even for purely tabular data~\citep{stoian2026tabsurvey,lautrup2024syntheval}, let alone for mixed tabular and free-text data. Distinguishability is assessed using multiple LLMs as judges, since different LLMs can themselves reach different conclusions about whether a given record is real or synthetic. To understand which part of NIFTSy is responsible for the quality of the generated free text, we perform three controlled comparisons: removing retrieval, replacing the retrieved examples with random ones under the same target output length, and comparing NIFTSy with an LLM-based tabular baseline named GReaT~\citep{borisov2023language} that fine-tunes on complete rows and jointly generates structured and free-text fields. Complete definitions and implementation details for each measure are provided in Section~\ref{sec:eval}.

Our work makes six contributions. First, we introduce \textbf{NIFTSy}, a framework for synthesizing mixed structured and free-text data sets without exposing complete real records. Second, we separate differentially private structured synthesis from retrieval-guided free-text generation, enabling each modality to use a method suited to its distinct privacy risks. Third, we provide empirical evidence that retrieval, through its examples and the length target derived from them, brings generated text closer to real text in length, distribution, and meaning. With the same target output length, retrieved examples also outperform random examples in distribution and in consistency with the structured attributes. Fourth, NIFTSy's modular design keeps the LLM component interchangeable, allowing new models to be adopted without retraining or redesigning the rest of the pipeline, and supports parallel text generation. Fifth, we present a comprehensive evaluation protocol for mixed synthetic data comprising both tabular and free-text features, measuring fidelity, distinguishability, utility, and privacy. Finally, we demonstrate NIFTSy across multiple public data sets and LLMs, with experiments on retrieval, fine-tuning, runtime, and monetary cost.

The remainder of the paper reviews related work (Section~\ref{sec:related}), presents the NIFTSy framework (Section~\ref{sec:method}), describes the evaluation protocol and experimental setup (Sections~\ref{sec:eval} and~\ref{sec:datasets}), reports results (Section~\ref{sec:results}), and discusses limitations and conclusions (Sections~\ref{sec:discandlimit} and~\ref{sec:conclude}). We release the NIFTSy implementation and experimental configurations in the accompanying repository~\citep{repository}.

\section{Related Work}
\label{sec:related}

Privacy is a central concern in synthetic data generation, particularly for sensitive domains such as healthcare~\citep{hipaa2013} and education~\citep{zhou2026mathedpii}, where attributes may contain identifying information. Differential privacy (DP) provides a formal framework for limiting information leakage from individual records, and differentially private synthesis methods apply this framework to structured tabular data~\citep{dwork2006dp,npgc2026}.


Free text introduces an additional challenge because it can contain rare or personally identifiable information (PII)~\citep{zhou2026mathedpii}, not covered by guarantees that apply only to structured tabular data synthesis. Synthetic data, therefore, require explicit privacy evaluation rather than being assumed to provide anonymity~\citep{ganev2023dcr}. This need is particularly relevant for LLM-based synthesis, where evaluation can also depend on the LLM used as a judge, whose verdicts are subject to position, verbosity, and self-enhancement biases~\citep{zheng2023judging}, motivating evaluations that report several metrics and judges in a consistent and transparent format~\citep{ghosh2026evalcards}. Frameworks such as Synthcity~\citep{qian2023synthcity} further support systematic benchmarking of synthetic data generators across modalities, with particular attention to privacy, utility, and fairness.

These evaluation requirements motivate the choice of synthesis method for each data modality. Structured tabular data has traditionally been generated using statistical and deep generative models designed for numerical and categorical features. Methods such as CTGAN~\citep{xu2019modeling}, TabDDPM~\citep{kotelnikov2023tabddpm}, TabMT~\citep{gulati2023tabmt}, and NPGC~\citep{npgc2026} model numerical and categorical columns and their dependencies. Recent evaluations have shown that statistical methods can match or outperform more complex generative models in preserving structured tabular distributions~\citep{miletic2025utility}, motivating our use of NPGC for structured tabular data synthesis. However, these approaches cannot generate free-text fields, so data sets containing descriptions, narratives, or other unstructured fields require different methods to synthesize complete records.

Recent work has instead used LLMs as tabular synthesizers. \citet{borisov2023language} introduced GReaT, which serializes complete rows as text and fine-tunes an LLM on the resulting sequences. Subsequent methods extend language-model-based tabular synthesis through alternative architectures, training strategies, and representations~\citep{solatorio2023realtabformer, zhang2023taptap, zhao2023tabula, kwok2025greater}. These approaches generally require training or fine-tuning on each data set and assign the LLM the task of learning the distribution of structured features from serialized rows. NIFTSy instead uses a dedicated structured synthesizer and reserves the LLM solely for free-text generation.

Retrieval-augmented generation (RAG) conditions language-model generation on information retrieved from an external corpus~\citep{lewis2020rag}. When the corpus contains sensitive data, including retrieved content in the model context can introduce privacy and disclosure risks~\citep{zeng2024ragprivacy}; differentially private methods instead generate text from private examples with formal guarantees~\citep{tang2024dpicl,xie2024dpapi}. NIFTSy adapts this idea by retrieving only free-text examples from structurally similar real records, conditioned on a synthetic rather than a real profile, and using them as few-shot demonstrations~\citep{brown2020fewshot} that shape the generated text's form as well as its content, an approach aligned with broader efforts toward context-aware AI systems~\citep{liu2025learningcontext,hatchett2026context}. 

Beyond retrieval, NIFTSy's architecture is flexible and designed to support the use of private local LLMs or frontier models contingent on the nature of the data and the specific use case for synthesis. Moreover, this modular synthesis architecture allows the LLM component to evolve independently of the rest of the pipeline and avoids the substantial runtime and computational costs associated with fine-tuning on each data set~\citep{wan2024efficientllm}. 


\section{NIFTSy}
\label{sec:method}

NIFTSy generates a synthetic version of a data set that contains both structured columns, which store categorical and numerical values, and free-text columns that contain unrestricted natural language. NIFTSy consists of two stages. The first stage synthesizes the structured columns using the differentially private non-parametric Gaussian copula (NPGC) of \citet{npgc2026}, described in Section~\ref{sec:method:tabular}. The second stage generates the free-text columns using a retrieval-conditioned LLM. For each synthetic structured row, the $k$ most similar real rows, where $k$ is a fixed hyperparameter, are retrieved from the real data set, and only their free-text entries are used to guide generation. Consequently, no complete real row appears in any LLM prompt during inference. Section~\ref{sec:method:retrieval} describes the top-$k$ retrieval procedure, and Section~\ref{sec:method:textgen} describes the subsequent free-text generation. Figure~\ref{fig:overview} summarizes the complete pipeline.


We introduce the notation used throughout this section. Let the real data set contain $n$ rows, each with $S$ structured columns and $L$ free-text columns. We represent a real row as $(\mathbf{s}, \mathbf{t})$, where $\mathbf{s} = (s^{(1)}, \ldots, s^{(S)})$ contains the $S$ structured features and $\mathbf{t} = (t^{(1)}, \ldots, t^{(L)})$ contains the $L$ free-text entries. NIFTSy generates a synthetic data set of the same form, with each synthetic row denoted by $(\tilde{\mathbf{s}}, \tilde{\mathbf{t}})$.

\subsection{Structured-Column Synthesis with a Non-Parametric Gaussian Copula}\label{sec:method:tabular}

We generate the structured columns $\tilde{\mathbf{s}}$ using the non-parametric Gaussian copula synthesizer (NPGC) of \citet{npgc2026}. Given the structured columns of the real data set, NPGC learns a differentially private Gaussian copula and samples synthetic structured rows. NPGC privatizes both the marginal distributions and the correlation matrix using the Laplace mechanism~\citep{dwork2006dp}, dividing the privacy budget equally between them, and corrects the noisy correlation matrix to be positive semi-definite. We use the NPGC default of $\varepsilon=1$ throughout this work, a commonly used operating point in the differential privacy literature, and refer to \citet{npgc2026} for the complete privacy accounting.

We also retain the latent Gaussian representations of the real and synthetic structured rows. For real row $i$ and synthetic row $j$, we denote these as $\mathbf{z}_i$ and $\tilde{\mathbf{z}}_j$ respectively, obtained by mapping each coordinate of $\mathbf{s}_i$ (or $\tilde{\mathbf{s}}_j$) through its learned marginal distribution and then the standard normal quantile function, so each coordinate of $\mathbf{z}_i$ is marginally standard normal~\citep{npgc2026}; the free-text fields $\mathbf{t}$ play no role in this mapping. These representations embed structured columns, including continuous, integer, and categorical variables, into a common continuous space, enabling consistent distance computations without requiring feature-specific distance functions and enabling top-$k$ retrieval of real rows for each synthetic structured row as detailed in Section~\ref{sec:method:retrieval}.

\begin{figure}[!t]
    \centering
    \includegraphics[width=0.98\linewidth]{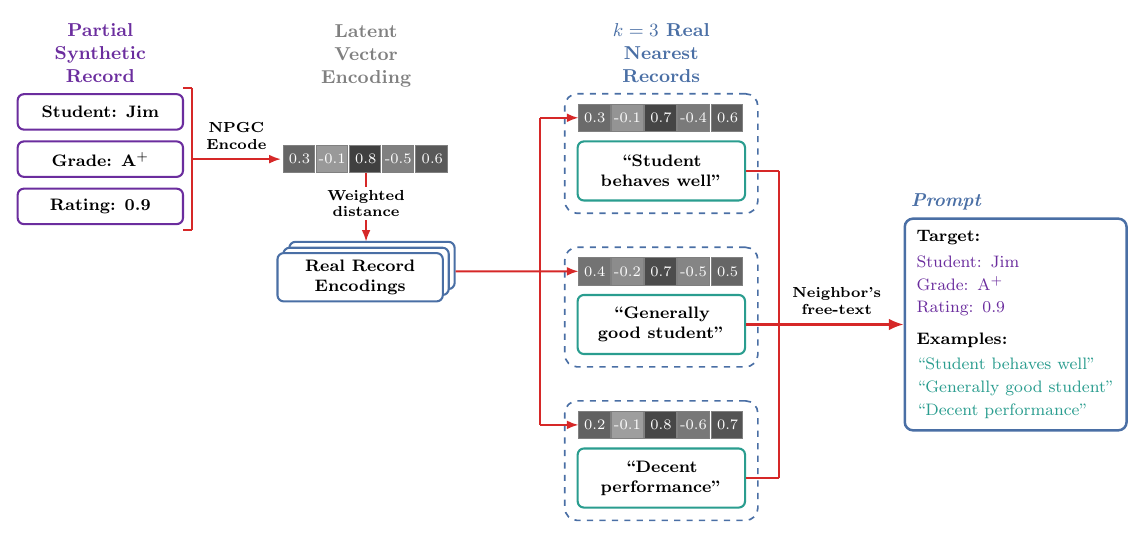}
    \caption{\textbf{Top-$k$ retrieval.} NPGC encodes the structured attributes of each real and synthetic record into a shared Gaussian latent space. For each synthetic record, NIFTSy computes its distance to every real record and retrieves the $k$ closest. Only the free-text fields of the retrieved records are passed to the LLM as contextual examples. The figure illustrates $k=3$ for clarity.}
    \label{fig:retrieval-1}
\end{figure}

\subsection{Retrieval in Copula Latent Space}\label{sec:method:retrieval}

For each synthetic row $\tilde{\mathbf{z}}_j$ in the Gaussian latent space, we select the $k$ real rows closest to it under a weighted Euclidean distance and use their free-text fields as examples for generation. We refer to this step as \emph{top-$k$ retrieval}. Because NIFTSy generates $L$ free-text columns in order, retrieval is performed once per column, yielding a separate retrieved row index vector $\mathbf{r}_j^{(\ell)}$ for each column $\ell = 1, \dots, L$. Throughout this work, we use $k=5$ few-shot demonstrations~\citep{brown2020fewshot}. The retrieved examples also set the prompt's target word range, computed from their lengths (Appendix~\ref{app:prompting}), so retrieval guides both the content and the length of the generated text. Section~\ref{sec:results:ablation} evaluates their combined and separate effects. Larger values of $k$ provide additional contextual examples at the cost of longer prompts and increased retrieval time, whereas smaller values reduce both the amount of context and computational cost. The special case $k=0$ disables retrieval entirely and is evaluated as an ablation in Section~\ref{sec:results:ablation}. 

For the first free-text column ($\ell=1$), no synthetic free-text has been generated yet, so retrieval is based solely on the structured latent representations. Before retrieval, each real and synthetic latent vector $\mathbf{z}_i$ and $\tilde{\mathbf{z}}_j$ is L2-normalized to a unit vector, so the distance is a chord on the unit sphere and is invariant to scale variations in the latent space. Let $w_d \geq 0$ be an optional per-feature weight that practitioners set according to each feature's importance (Section~\ref{sec:datasets:hparams}), where $d = 1, \dots, S$ indexes the structured features; the default $w_d = 1$ recovers the standard Euclidean distance, while larger values assign greater importance to specific features. The structured distance between synthetic row $j$ and real row $i$ is
 
\begin{equation}
d_{\text{struct}}^2
:= 
\|\tilde{\mathbf{z}}_j - \mathbf{z}_i\|^2_W
=
\sum_{d=1}^{S} w_d \big(\tilde{z}_j^{(d)} - z_i^{(d)}\big)^{2}.
\label{eq:dist-single}
\end{equation}

\begin{figure}[!t]
    \centering
    \includegraphics[width=0.98\linewidth]{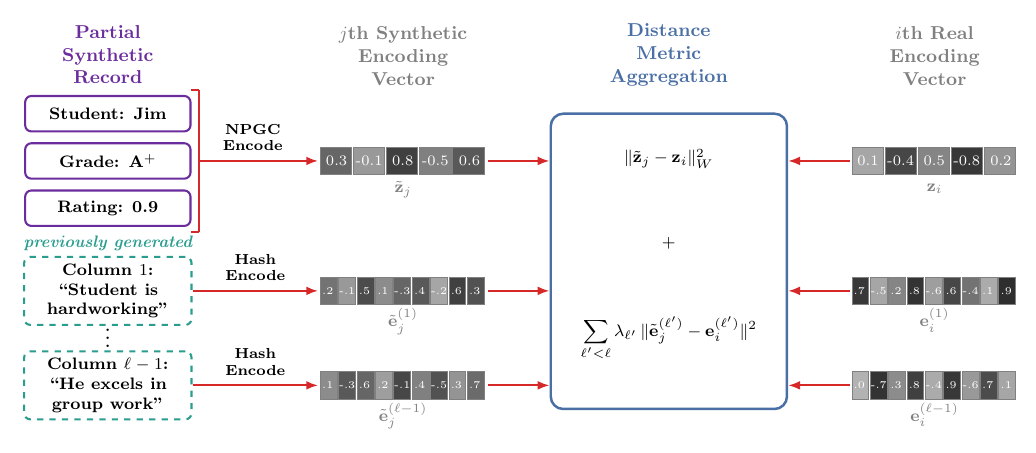}
    \caption{\textbf{Top-$k$ retrieval with multiple free-text columns.} Retrieval for the first free-text column uses only the structured latent representation. For each subsequent free-text column, NIFTSy encodes the previously generated free-text columns and combines their distances, as defined in Eqs.~\ref{eq:dist-single} and~\ref{eq:dist-blend}.}
    \label{fig:retrieval-2}
\end{figure}

Top-$k$ retrieval over the real rows yields, for each synthetic row $j$ and free-text column $\ell$, an ordered set of $k$ retrieved row indices $\mathbf{r}_j^{(\ell)} \subset \{1, \dots, n\}$, sorted by ascending distance, where $n$ is the number of real rows. The free-text entries of these retrieved rows are then used as contextual examples when generating $\tilde{t}_j^{(\ell)}$.

When multiple free-text columns are present ($L>1$), retrieval for column $\ell > 1$ can additionally incorporate the embeddings of the previously generated text columns $\ell' < \ell$. NIFTSy generates free-text columns in order $\ell = 1, \dots, L$. After generating column $\ell'$, we compute an embedding block $\mathbf{E}^{(\ell')} \in \mathbb{R}^{n \times h}$ for the real text and $\tilde{\mathbf{E}}^{(\ell')} \in \mathbb{R}^{\tilde{n} \times h}$ for the synthetic text using a hashed-vector representation of fixed dimension $h$: each text entry is tokenized into words, each word is deterministically mapped via MD5 to one of $h$ buckets, and the resulting bucket counts are L2-normalized, rather than a learned embedding model. Here $\tilde{n}$ is the desired number of samples a practitioner requests from the synthesizer. This is an unsigned variant of the hashing trick~\citep{weinberger2009hashing}: without its random sign, collisions between different words bias inner products upward, an effect that shrinks as $h$ increases. We set $h=768$ throughout this work to balance computational cost and the ability to capture text similarities. Since most free-text entries contain only a few sentences and longer entries are truncated, this dimension provides a practical choice for text retrieval. The blended distance used for retrieval at column $\ell$ is

\begin{equation}
d_{\ell}^2
:=
d_{\text{struct}}^{2}(\tilde{\mathbf{z}}_j, \mathbf{z}_i)+
\sum_{\ell' < \ell}
\lambda_{\ell'} \| \tilde{\mathbf{e}}_j^{(\ell')} - \mathbf{e}_i^{(\ell')} \|^2.
\label{eq:dist-blend}
\end{equation}

Each text embedding vector is similarly L2-normalized before distance computation, so each component of the blended distance in Eq.~\ref{eq:dist-blend} is bounded between $0$ and $4$ (for $w_d\le 1$). This places the structured and text components on a common bounded scale, enabling $\lambda_{\ell'}$ to directly control their relative weighting. Throughout this work, we set $\lambda_{\ell'}=0.01$ for all text columns, with optional per-column overrides. This choice prioritizes structural similarity while enabling previously generated text to serve as a secondary retrieval signal to refine row selection among similar candidates. For data sets with $L=1$ free-text column, the sum over $\ell'<\ell$ is empty, and Eq.~\ref{eq:dist-blend} reduces to Eq.~\ref{eq:dist-single}. A detailed mathematical justification for the choice of $\lambda_{\ell'}$ is in Appendix~\ref{app:theorem}. Retrieval is performed entirely before LLM inference, and row indices are used only to identify the real rows whose free-text fields alone are included as prompt exemplars; the retrieval index itself is never exposed to the LLM.

\subsection{Free-Text Generation}\label{sec:method:textgen}

\begin{figure}[!t]
\centering
\begin{tcolorbox}[
    colback=gray!6,
    colframe=gray!45,
    title={\small\textbf{NIFTSy prompt template}},
    fonttitle=\bfseries,
    width=\columnwidth,
    boxrule=0.4pt,
    left=6pt, right=6pt, top=4pt, bottom=4pt
]
\small
\textbf{Task:} Generate a \texttt{teacher\_comment} for the following record.

\medskip
\textbf{Target profile} (synthetic, no real data):
\begin{itemize}[nosep, leftmargin=1.2em]
    \item \texttt{grade}: \texttt{A+}
    \item \texttt{participation\_score}: \texttt{0.9}
    \item \texttt{absences}: \texttt{1}
\end{itemize}

\medskip
\textbf{Retrieved examples} (do not copy; use for themes and style only):

\textit{Example 1:} \texttt{Student demonstrates exceptional commitment and consistently exceeds expectations\ldots}

\textit{Example 2:} \texttt{An extremely motivated learner who actively contributes to class dis\-cussions\ldots}\\
\ldots

\medskip
\textbf{Instruction:} Write a single \texttt{teacher\_comment} that matches
the target profile. Do not reproduce the examples verbatim.
\end{tcolorbox}
\small
\caption{\textbf{Prompt template.} Placeholders are filled at inference time using the synthetic structured row and sanitized excerpts from the top-$k$ retrieved rows. Complete real rows are never included in the prompt. The template accommodates diverse free-text column types without modification.}
\label{fig:prompt-template}
\end{figure}

For each synthetic structured row, we construct a prompt that combines the synthetic structured attributes with the free-text fields of its top-$k$ retrieved rows: the structured attributes define \emph{what} should be generated, while the retrieved examples illustrate \emph{how} similar records are typically written, without being copied individually (Figure~\ref{fig:prompt-template}). Because free-text fields may contain arbitrary user-written content, the retrieved text is sanitized and truncated to remove prompt-injection patterns and limit the amount of copied context; the full prompt template and preprocessing are in Appendix~\ref{app:prompting}. When a retrieved row has no text in the column, our implementation passed the string ``nan'' to the prompt as its example. The comparison of retrieved and random examples (Section~\ref{sec:eval:comparisons}) skips such rows instead. The same prompt template is used for every supported LLM, and we implement the generation stage as a model-agnostic component that supports both hosted APIs and locally deployed models without modifying the retrieval or prompting pipeline.

At inference time, the LLM receives only the synthetic structured attributes and the sanitized free-text excerpts of the top-$k$ retrieved rows; it never receives the complete real data set, the retrieval index, or any structured real record, and the retrieved row indices are discarded after generation and not included in the released synthetic data set. This separation between structured synthesis and free-text generation is a key design principle of NIFTSy: an attacker is assumed to have access only to $\mathcal{S}_{\mathrm{syn}}$ and the published description of NIFTSy, while the privacy properties of the released data set are evaluated empirically in Section~\ref{sec:eval:privacy}.

\section{Evaluation Protocol}
\label{sec:eval}

A single metric is insufficient to evaluate synthetic data sets containing both structured and free-text data~\citep{stoian2026tabsurvey, lautrup2024syntheval}. For example, Distance-to-Closest-Record (DCR), one of the most widely reported privacy metrics for synthetic data~\citep{platzer2021holdout}, has been shown to be insufficient when used in isolation, because synthetic data can pass it while still revealing training records~\citep{ganev2023dcr}, and it cannot detect leakage through free-text columns. Structured and free-text columns exhibit different statistical properties and require complementary measures of fidelity, distinguishability, utility, and privacy. We therefore evaluate NIFTSy along five dimensions: structured and joint fidelity, described in Section~\ref{sec:eval:fidelity}; distinguishability and downstream utility, described in Section~\ref{sec:eval:perceptual}; controlled comparisons that evaluate retrieval and the GReaT-style fine-tuning baseline, described in Section~\ref{sec:eval:comparisons}; structured-data privacy, described in Section~\ref{sec:eval:privacy}; and runtime and monetary cost, described in Section~\ref{sec:eval:runtime-cost}. Where applicable, we calibrate evaluation metrics against real data from the same split to distinguish synthetic-to-real differences from variation observed between real samples.

For evaluation, we cap each real data set at $20{,}000$ randomly sampled rows and split it randomly into a training set $\mathcal{R}_{\mathrm{tr}}$ (80\%) and a holdout set $\mathcal{R}_{\mathrm{ho}}$ (20\%), with random seed 42. NPGC, retrieval, and the \Qseven baseline use the complete real data set, so $\mathcal{R}_{\mathrm{ho}}$ serves as a real reference sample, not as unseen data, for the fidelity, distributional-distance, LLM judge, and downstream-utility evaluations in Sections~\ref{sec:eval:fidelity} and~\ref{sec:eval:perceptual}, calibrated against $\mathcal{R}_{\mathrm{tr}}$. Only the privacy evaluation in Section~\ref{sec:eval:privacy} and the example-selection comparison in Section~\ref{sec:eval:comparisons} fit the structured synthesizer on $\mathcal{R}_{\mathrm{tr}}$ alone, so $\mathcal{R}_{\mathrm{ho}}$ remains unseen. The example-selection comparison also uses only $\mathcal{R}_{\mathrm{tr}}$ for retrieval and the length target. We generate up to $20{,}000$ synthetic rows per data set, matching this sample budget.

\subsection{Fidelity}\label{sec:eval:fidelity}

We evaluate fidelity at four levels: univariate, bivariate, and trivariate metrics measure how well NIFTSy preserves individual feature distributions and relationships among pairs and triplets of features, respectively, while a joint metric uses a learned discriminator over both structured and free-text features to assess whether complete synthetic records match the original data's distribution.

We compute univariate, bivariate, and trivariate distribution-match accuracies on the structured columns using \texttt{mostlyai-qa}~\citep{sidorenko2025benchmarking}, and combine them into an overall structured fidelity score that weights each component equally, with $1.0$ representing a perfect match. Appendix~\ref{app:evaluation_details} provides the full component definitions and implementation details.

The SDMetrics library~\citep{sdv2023} evaluates the distinguishability of real and synthetic data using a discriminator exclusively on structured columns~\citep{lopezpaz2017c2st}. We extend this discriminator-based fidelity evaluation to mixed structured and free-text data using a joint representation that includes both feature types; the free-text component uses standard term frequency--inverse document frequency (TF-IDF) embeddings reduced with truncated singular value decomposition (SVD)~\citep{pedregosa2011sklearn}. We train a logistic regression discriminator to distinguish synthetic rows from real holdout rows and report the area under the receiver operating characteristic curve (AUROC), where values closer to $0.5$ indicate lower distinguishability. We compare the synthetic AUROC with a real-training-versus-real-holdout calibration baseline to account for natural variation between real samples. Implementation and feature-construction details are in Appendix~\ref{app:joint-fidelity}.

\subsection{Distinguishability and Utility}\label{sec:eval:perceptual}

We complement the statistical fidelity metrics with quality metrics that assess properties of the generated free text not captured by distributional statistics alone. These metrics measure distributional similarity, semantic similarity, and distinguishability from the perspective of LLMs. Together, they assess complementary properties of the generated text that are not captured by structured-data fidelity alone.

We measure the similarity between the distributions of real and synthetic free-text using the maximum mean discrepancy (MMD) and the Fr\'echet distance~\citep{gretton2012mmd, heusel2017fid}. Both metrics compare distributions of text representations rather than individual documents, with lower values indicating greater similarity. We calibrate each metric using the corresponding real-training-versus-real-holdout distance and report the synthetic distance as a ratio relative to this real-to-real baseline. A ratio of $1$ therefore corresponds to the distance observed between two real samples, while larger values indicate greater distributional separation. We also evaluate semantic and distributional text similarity using BERTScore F1~\citep{zhang2020bertscore} and MAUVE~\citep{pillutla2021mauve}. BERTScore measures semantic similarity between generated and real text, while MAUVE compares their distributions in a learned representation space. Higher values indicate greater similarity for both metrics. The two metrics provide complementary assessments of the generated free-text. Appendix~\ref{app:distributional-distance} provides additional metric and implementation details.

We additionally evaluate linguistic quality, the extent to which synthetic text reproduces surface-level properties of real text that the distributional and semantic similarity metrics above do not directly capture, motivated by evidence that LLM-generated text can be less lexically and syntactically diverse than human-written text despite being semantically coherent~\citep{guo2025linguisticdiversity,shaib2024templates}. We measure mean document length (word count), lexical diversity using the moving-average type--token ratio (MATTR)~\citep{covington2010mattr}, and phrase repetition using Distinct-2~\citep{li2016diversity}, the fraction of distinct word bigrams among all bigrams. Appendix~\ref{app:linguistic-quality} provides metric definitions and implementation details.

We evaluate distinguishability by following the classifier two-sample test framework, using an LLM as a binary classifier to distinguish real from synthetic data~\citep{lopezpaz2017c2st}. We perform this evaluation both on individual free-text columns and on complete rows containing the structured attributes and all free-text fields. Lower classification accuracy indicates that synthetic data is more difficult to distinguish from real data, with $0.5$ corresponding to random guessing. Because LLM judges exhibit systematic biases~\citep{zheng2023judging} and may favor text from their own model family, we report results from multiple judge LLMs rather than relying on a single evaluator. Judge-specific comparisons and their corresponding statistical tests are reported with the relevant results. Appendix~\ref{app:judge-results} reports the column-level and whole-row judge results for each generator.

We evaluate downstream utility using the train-on-synthetic, test-on-real (TSTR) protocol~\citep{esteban2017tstr}. For data sets with a designated binary prediction target, we train a standard logistic regression classifier~\citep{pedregosa2011sklearn}, whose simplicity limits confounds from classifier-specific tuning, on the synthetic data and evaluate it on the real holdout set, consistent with its use for the joint fidelity discriminator in Section~\ref{sec:eval:fidelity}. As a real-data baseline, we train the same classifier on the real training data and evaluate it on the same holdout set. We report AUROC and balanced accuracy. Smaller differences between the synthetic-trained and real-trained classifiers indicate greater preservation of the task's feature--target relationships.

\subsection{Ablations and Baseline Comparisons}
\label{sec:eval:comparisons}

We conduct three controlled comparisons to evaluate the contribution of retrieval and the choice of examples, and to compare NIFTSy with a fine-tuned LLM synthesis approach. 

First, we evaluate the contribution of retrieval by comparing the complete NIFTSy pipeline with $k=5$ against an otherwise identical configuration with $k=0$. Setting $k=0$ removes the retrieved examples and the length target derived from them, which then defaults to the column's maximum word budget; the synthetic structured rows, LLM, and remaining settings are unchanged. The ablation therefore measures the combined effect of the examples and their length target. Both configurations use the same NPGC-generated structured rows. We compare $k=5$ and $k=0$ on the free-text quality metrics, word count, and whole-row accuracy from each LLM judge (Section~\ref{sec:eval}), using two-sided exact binomial sign tests on the paired comparisons (Appendix~\ref{app:stat-testing}). Complete results appear in Appendix~\ref{app:ablation}.

Second, we test whether retrieved examples help beyond their length target, and whether retrieval improves on random selection. Three prompt variants differ only in their examples: none ($k=0$), five random real examples (Random), and the five retrieved examples of NIFTSy ($k=5$). All use the same NPGC rows and the same length instruction, the interquartile range of the column's real word counts. Examples with missing text are skipped. NPGC, retrieval, and the length target use only $\mathcal{R}_{\mathrm{tr}}$, and \Gfl generates $2{,}000$ rows per data set. We compare the variants on MMD, BERTScore, and text--attribute consistency. MMD and BERTScore compare texts as collections; consistency checks whether each text agrees with the structured attributes of its own row. It measures how well a logistic regression on TF-IDF features, trained on real text, recovers these attributes from the text~\citep{wiseman2017challenges,dathathri2020pplm}, relative to texts shuffled across rows~\citep{ojala2010permutation}. A value of $0$ means no agreement beyond chance, and higher values indicate greater consistency. We report bootstrap $95\%$ intervals for the difference between $k=5$ and Random (Appendix~\ref{app:ablation}).

Third, we compare NIFTSy with a GReaT-style~\citep{borisov2023language} baseline that fine-tunes \QsevenFull~\citep{qwen2_5technicalreport2024} separately on each data set and jointly generates the structured and free-text fields. We compare the two approaches using the structured fidelity metrics defined in Section~\ref{sec:eval:fidelity} and whole-row LLM judge accuracy defined in Section~\ref{sec:eval:perceptual}. For structured fidelity, we apply a two-sided exact binomial sign test across data sets. For whole-row distinguishability, we apply a two-sided exact binomial sign test to the non-tied individual-judge comparisons to assess whether the two approaches differ consistently. The specific generator and judge configurations used in these comparisons are described in Section~\ref{sec:datasets:generators_and_judges}, with complete GReaT baseline results and configuration-specific comparisons in Appendix~\ref{app:great_ablation}.

\subsection{Privacy}\label{sec:eval:privacy}

We evaluate privacy in the structured columns of the synthetic data using three measurements: Identical-Match Rate (IMR), Distance to Closest Record (DCR), and membership inference attack (MIA). Each measurement targets a different form of potential disclosure, and we report all three because similarity-based privacy proxies are unreliable on their own~\citep{ganev2023dcr}; together they still provide empirical evidence, not a guarantee. All three compare real training rows with unseen holdout rows, so for this evaluation we fit NPGC, which alone generates NIFTSy's structured columns, on $\mathcal{R}_{\mathrm{tr}}$ only, three times per data set, and report the mean over the three runs.


We measure the Identical-Match Rate (IMR) as the fraction of synthetic rows identical to a real training row after the encoding used by \texttt{mostlyai-qa}, and compare it with the fraction identical to a real holdout row, which no generator saw. An IMR close to this holdout reference indicates that matches arise from common value combinations rather than from copied training rows.

We measure Distance to Closest Record (DCR) by comparing each synthetic row with its nearest real training and holdout records~\citep{park2018tablegan}. We report the DCR share~\citep{platzer2021holdout}, defined as the fraction of synthetic rows whose nearest training record is closer than their nearest holdout record. A value near $0.5$ indicates that synthetic rows are approximately equally likely to be closer to training and holdout records, whereas values above $0.5$ indicate greater proximity to the training data. We compute both measurements using \texttt{mostlyai-qa}~\citep{sidorenko2025benchmarking}. 

We evaluate a membership inference attack (MIA) by testing whether an attacker can distinguish real training rows from real holdout rows using only their distance to the nearest synthetic row~\citep{shokri2017mia,chen2020ganleaks}. We report the worst-case AUROC, $\max(\mathrm{AUROC},1-\mathrm{AUROC})$, so that $0.5$ represents chance-level membership inference and larger values indicate a stronger membership signal. NPGC samples only category labels observed in $\mathcal{R}_{\mathrm{tr}}$, so in name-like columns, such as titles or artist names, a label that appears in the synthetic data reveals a training row. We therefore report the MIA both on all structured columns and without such high-cardinality label columns, defined as non-numeric columns whose distinct values exceed $5\%$ of rows, separating this label disclosure from the remaining membership signal. Per-run results and implementation details are in Appendix~\ref{app:privacy}.

\subsection{Runtime and Cost}
\label{sec:eval:runtime-cost}

We measure wall-clock generation time for a fixed benchmark of $n=500$ synthetic rows per data set, independent of each data set's full training size, across the six free-text data sets, and record API usage and monetary cost for the hosted models. The benchmark runs the complete pipeline on a $500$-row sample of each data set, so its time is dominated by text generation; full-scale times are in Appendix~\ref{app:runtime_cost}. Runtime depends on hardware, inference implementation, and available parallelism and should therefore be interpreted as deployment-specific rather than as an intrinsic property of each model. NIFTSy generates free-text fields independently for each synthetic row, making generation naturally parallelizable through concurrent API requests. We run \Gfl with $64$ and with $8$ parallel requests, and \GPT with $8$, the highest concurrency our account's rate limits allowed, so that the two hosted models are compared at the same concurrency. We also measure \Qfourteen runtime (local deployment), where performance depends on the available GPU, inference configuration, and batching strategy. We report monetary costs only for the hosted models, \Gfl and \GPT, at their standard list prices; local models instead incur computational costs that depend on hardware ownership, utilization, energy pricing, and deployment conditions. Appendix~\ref{app:runtime_cost} provides runtime for each data set, token usage, deployment configuration, and a monetary cost breakdown.

\section{Experimental Setup}
\label{sec:datasets}

We evaluate NIFTSy across multiple tabular data sets, generator configurations, and LLM judges. This section describes the data sets and their structured and free-text columns, the generator and judge models, the principal generation parameters, and the computational environment used in the experiments. Additional implementation and evaluation details are provided in the corresponding appendices. To support reproducibility, we release the implementation, configuration files, and experimental metadata used in our experiments in the accompanying repository~\citep{repository}.

\subsection{Data Sets}\label{sec:datasets:datasets}

\begin{table}[tbp]
\centering
\footnotesize
\begin{tabular}{lrrrl}
\toprule
\textbf{Data set} & \textbf{$n_{\mathrm{train}}$} & \textbf{$n_{\mathrm{holdout}}$} & \textbf{\# cols.} & \textbf{Free-text cols.} \\ \midrule
\dsAdult      & 16{,}000 & 4{,}000 & 18 & job\_description, daily\_tasks, work\_snippet \\
\dsAirbnb     & 16{,}000 & 4{,}000 & 24 & name, amenities \\
\dsComplaint  & 16{,}000 & 4{,}000 & 15 & consumer\_complaint\_narrative \\
\dsJobs       & 14{,}304 & 3{,}576 & 14 & description \\
\dsKick       & 16{,}000 & 4{,}000 & 11 & name \\
\dsNetflix    & 7{,}045  & 1{,}762 & 11 & title, cast, description \\
\dsEnglish    & 2{,}864  & 716     & 7  & -- \\
\dsSpotify    & 16{,}000 & 4{,}000 & 19 & -- \\
\dsStudent    & 464      & 116     & 12 & -- \\
\bottomrule
\end{tabular}
\caption{\textbf{Data sets.} The table reports the training and holdout sample sizes for NIFTSy evaluation, the total number of columns (\# cols.), counting both structured and free-text columns, and the free-text columns used for generation. Training and holdout sizes follow the 80/20 split.}
\label{tab:datasets}
\end{table}

We evaluate NIFTSy on nine public data sets spanning different domains, data set sizes, and combinations of structured and free-text features. Six data sets contain one or more free-text columns, while three contain only structured features. The structured-only data sets evaluate the structured synthesis component independently and verify that NIFTSy remains applicable when free-text generation is not required. We also include two data sets containing artificially generated text as stress cases. In \dsAdult, an LLM generated the free-text columns, which NIFTSy treats as text during synthesis. In \dsEnglish, the phrase-based responses are treated as categorical features and synthesized by NPGC. Table~\ref{tab:datasets} summarizes the data sets used in this study. Further details and complete references for each data set are in Appendix~\ref{app:Datasets1}.

\subsection{Generators \& Judges}\label{sec:datasets:generators_and_judges}
We evaluate five generator configurations across all applicable data sets. The configurations are designed to test whether NIFTSy is robust to the choice of LLM and whether retrieval provides an advantage over generation without retrieval and LLM fine-tuning. Table~\ref{tab:generators} lists the five models and their roles.

The first three configurations use the complete NIFTSy pipeline with $k=5$ and differ only in the LLM used for free-text generation. We evaluate \GflFull (\Gfl) and \GPTFull (\GPT) as hosted models~\citep{gemini2026flashlite, openai2026gpt6luna}, and \QfourteenFull (\Qfourteen) as a locally deployed model~\citep{qwen2_5technicalreport2024}. All other NIFTSy components and hyperparameters remain fixed across these configurations. The comparison with no retrieval and the fine-tuning baseline are defined separately in Section~\ref{sec:eval:comparisons}.

\begin{table}[tp]
\centering
\footnotesize
\begin{tabular}{llll}
\toprule
\textbf{Label} & \textbf{Model} & \textbf{Provider} & \textbf{Role} \\ \midrule
\Gfl       & \GflFull       & Hosted (Gemini API) & Generator, judge \\
\Pro       & \ProFull       & Hosted (Gemini API) & Judge \\
\GPT       & \GPTFull       & Hosted (OpenAI API) & Generator, judge \\
\Qfourteen & \QfourteenFull & Local (vLLM)        & Generator, judge \\
\Qseven    & \QsevenFull    & Local (vLLM)        & GReaT-style baseline \\
\bottomrule
\end{tabular}
\caption{\textbf{Models.} Generators produce the free text in NIFTSy, judges distinguish real from synthetic data, and \Qseven is the GReaT-style fine-tuned baseline~\citep{borisov2023language}. The comparison with no retrieval uses \Gfl with $k=0$.}
\label{tab:generators}
\end{table}

For the LLM-as-a-judge evaluation, we use four judge models: \Gfl, \ProFull (\Pro), \GPT, and \Qfourteen. \ProFull~\citep{gemini2026argon} is used only for judging, not generation, reflecting its higher per-token cost and runtime relative to the cheaper generators. The judges span a frontier reasoning model, two smaller hosted models, and a locally deployed open-source model, enabling us to assess whether evaluation results are consistent across different LLM types. \Gfl, \GPT, and \Qfourteen also appear as generators, enabling us to examine self-judge bias separately in Appendix~\ref{app:judge-bias}. All judges receive the same evaluation prompt, and complete judge configurations and inference parameters are in Appendix~\ref{app:judges}, and exact model identifiers are in Appendix~\ref{app:models}.

\subsection{Hyperparameters}\label{sec:datasets:hparams}

We use the same NIFTSy hyperparameters across all data sets and generator configurations unless otherwise stated. We fix the main parameters, including the privacy budget $\varepsilon$, the number of retrieved rows $k$, the retrieval weights, and the LLM sampling parameters, before running the experiments, and do not tune them per data set. The only setting specific to a data set is the maximum generation length for each free-text column, determined by that column's observed word-count statistics. Feature weights were fixed to $1.0$ for every data set except \dsNetflix, where country uses $w_d=5$ to prioritize retrieved rows with a similar country of origin, since \dsNetflix titles span multiple languages. Complete hyperparameter values and implementation settings are in the released configuration files~\citep{repository}.

\subsection{Hardware and Runtime Budget}\label{sec:datasets:hardware}

All locally deployed models were run on a single NVIDIA RTX A6000 GPU with $48$\,GB of memory. Both the $7$B and $14$B Qwen models fit on a single GPU, so no multi-GPU inference was required. For simplicity, \Qfourteen inference used a single GPU and processed requests in batches of $64$. Hosted models were accessed through their respective APIs using concurrent requests. 

Runtime depends strongly on the model and deployment configuration. Local \Qfourteen generation is constrained by the throughput of the single GPU used in our experiments, whereas hosted APIs can process many independent NIFTSy requests concurrently using provider-managed infrastructure. Consequently, differences in measured runtime reflect the deployment configuration rather than intrinsic differences in model generation speed. We therefore report wall-clock runtime, along with the hardware, batching, and concurrency configurations used for each model. Section~\ref{sec:eval:runtime-cost} describes the runtime and monetary cost evaluation protocol, while Appendix~\ref{app:runtime_cost} provides detailed hardware, inference, API concurrency, token usage, and runtime configurations.

\begin{figure}[!t]
    \centering
    \includegraphics[width=0.9\linewidth]{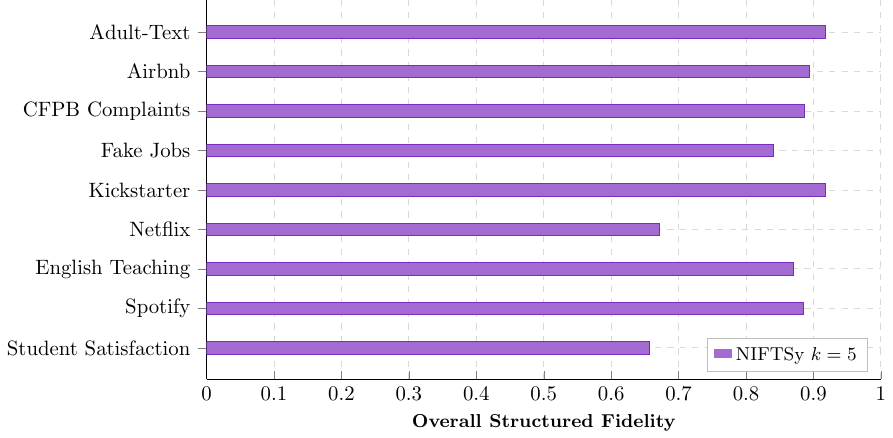}
    \caption{\textbf{Structured-data fidelity.} Overall fidelity averaged across the three LLM generators with $k=5$. Higher values indicate greater similarity between real and synthetic columns. Fidelity is high for most data sets and varies little across runs on the same data set.}
    \label{fig:fidelity-components}
\end{figure}

\section{Results}
\label{sec:results}

We present the results in six parts. We first evaluate structured and joint fidelity in Section~\ref{sec:results:fidelity}, followed by free-text quality and downstream utility in Section~\ref{sec:results:freetext}. We then evaluate retrieval in Section~\ref{sec:results:ablation} and compare NIFTSy with the fine-tuned GReaT-style~\citep{borisov2023language} baseline in Section~\ref{sec:results:finetune}. Section~\ref{sec:results:privacy} evaluates structured-data privacy using the three measures defined in Section~\ref{sec:eval:privacy}. Finally, Section~\ref{sec:results:runtime-cost} reports generation runtime and monetary cost under the evaluated deployment configurations.

\subsection{Fidelity}\label{sec:results:fidelity}

\textit{Structured fidelity.} NPGC generates the structured columns independently of the free-text generation stage, so the choice of LLM has no effect on structured-data fidelity. Figure~\ref{fig:fidelity-components} reports the mean fidelity across the three LLM generators with $k=5$. Across all metrics and data sets, the standard deviation across these three independent runs remains at or below $0.009$, reflecting NPGC's own run-to-run stochastic variation rather than any LLM-specific effect. Complete per-generator results, including standard deviations, are in Appendix~\ref{app:fidelity}.

Average overall structured fidelity ranges from $0.656$ to $0.918$ across data sets, as shown in Figure~\ref{fig:fidelity-components}. The lowest fidelity occurs for \dsStudent, by far the smallest data set evaluated ($580$ rows), consistent with a Gaussian copula being harder to fit reliably from limited data; the highest occurs for \dsAdult and \dsKick. Complete per-component (univariate, bivariate, trivariate) results are in Table~\ref{tab:fidelity-components}, Appendix~\ref{app:fidelity}.

\begin{table}[tbp]
\centering
\footnotesize
\begin{tabular}{lccc}
\toprule
\textbf{Data set} & \textbf{Calibration} & \textbf{Synthetic} & \textbf{$\Delta$} \\ \midrule
\dsAdult      & 0.506 & $0.642 \pm 0.027$ & 0.136 \\
\dsAirbnb     & 0.501 & $0.750 \pm 0.006$ & 0.249 \\
\dsComplaint  & 0.502 & $0.556 \pm 0.010$ & 0.053 \\
\dsJobs       & 0.529 & $0.562 \pm 0.007$ & 0.033 \\
\dsKick       & 0.505 & $0.577 \pm 0.005$ & 0.072 \\
\dsNetflix    & 0.549 & $0.552 \pm 0.009$ & 0.003 \\
\dsEnglish    & 0.503 & $0.538 \pm 0.053$ & 0.035 \\
\dsSpotify    & 0.502 & $0.756 \pm 0.001$ & 0.254 \\
\dsStudent    & 0.507 & $0.616 \pm 0.058$ & 0.109 \\
\bottomrule
\end{tabular}
\caption{\textbf{Joint structured and text fidelity.} Synthetic AUROC is reported as mean $\pm$ standard deviation across \Gfl, \GPT, and \Qfourteen. The calibration compares real-training with real-holdout rows and is identical across the three generators, so its SD is $0$. Values closer to $0.5$ indicate lower distinguishability. The difference $\Delta$ is Synthetic minus Calibration, with the same SD as Synthetic.}
\label{tab:joint-fidelity}
\end{table}

\textit{Joint fidelity.} Table~\ref{tab:joint-fidelity} reports the joint discriminator AUROC averaged across the three $k=5$ LLM generators, together with the real-training versus real-holdout calibration. The calibration remains close to $0.5$ across all data sets. The synthetic comparison is closest to calibration for \dsNetflix, \dsJobs, and \dsEnglish, with mean AUROC differences of at most $0.035$. In contrast, \dsSpotify, \dsAirbnb, \dsAdult, and \dsStudent show the greatest additional distinguishability, with mean differences of $0.254$, $0.249$, $0.136$, and $0.109$, respectively. Variation across generators is largest for \dsStudent and \dsEnglish. Complete per-generator results are in Appendix~\ref{app:joint-fidelity}.

\subsection{Free-Text Quality}\label{sec:results:freetext}

\textit{Distributional similarity.} Table~\ref{tab:full-quality} summarizes all four free-text quality metrics across the three $k=5$ LLM generators. Across free-text columns, the Fr\'echet ratio ranges from $4.8\times$ to $25.2\times$, while the MMD ratio ranges from $62.6\times$ to $231.1\times$. The lowest Fr\'echet ratios occur for the \dsNetflix columns, while \dsAirbnb exhibits the largest ratios and the greatest variation across generators. In particular, \dsAirbnb amenities reaches $25.2 \pm 17.6$ for Fr\'echet and $170.8 \pm 113.3$ for MMD, and \dsAirbnb name reaches the largest MMD ratio, $231.1 \pm 90.9$. All ratios exceed the real-to-real calibration baseline, indicating that synthetic free text remains distributionally distinguishable from real text, with the size of this gap varying substantially across data sets and columns.

\begin{table}[t]
\centering
\footnotesize
\begin{tabular}{lrcccc}
\toprule
\textbf{Data set (column)} & \textbf{$n_{\mathrm{train}}$} & \textbf{Fr\'echet} & \textbf{MMD} & \textbf{BERTScore F1} & \textbf{MAUVE} \\ \midrule
\dsAdult (job\_description)
    & 15{,}998 & 13.9 & 134.7 & 0.791 & 0.123 \\
\dsAdult (daily\_tasks)
    & 15{,}996 & 19.8 & 135.4 & 0.767 & 0.044 \\
\dsAdult (work\_snippet)
    & 15{,}998 & 21.0 & 88.7 & 0.783 & 0.103 \\
\dsAirbnb (name)
    & 15{,}993 & 22.0 & 231.1 & 0.705 & 0.178 \\
\dsAirbnb (amenities)
    & 16{,}000 & 25.2 & 170.8 & 0.808 & 0.004 \\
\dsComplaint (narrative)
    & 4{,}728  & 19.5 & 177.2 & 0.701 & 0.010 \\
\dsJobs (description)
    & 14{,}303 & 11.3 & 208.3 & 0.735 & 0.010 \\
\dsKick (name)
    & 16{,}000 & 15.5 & 195.9 & 0.685 & 0.270 \\
\dsNetflix (title)
    & 7{,}045  & 4.8 & 90.4 & 0.662 & 0.368 \\
\dsNetflix (cast)
    & 6{,}375  & 6.3 & 66.3 & 0.708 & 0.568 \\
\dsNetflix (description)
    & 7{,}045  & 6.2 & 62.6 & 0.720 & 0.163 \\
\bottomrule
\end{tabular}
\caption{\textbf{Free-text quality.} Fr\'echet and MMD are reported as ratios to the real-training versus real-holdout calibration distance. BERTScore F1 and MAUVE report semantic and distributional text similarity, respectively. Each cell reports the mean across \Gfl, \GPT, and \Qfourteen.}
\label{tab:full-quality}
\end{table}

Across the three $k=5$ LLM generators, the mean BERTScore F1 ranges from $0.662$ to $0.808$, with relatively little variation among LLMs. MAUVE varies more substantially across text columns, ranging from $0.004$ to $0.568$, with the highest score observed for the \dsNetflix cast column. Generated text retains semantic similarity to real text, while its ability to reproduce the broader distribution of real language varies substantially across data sets and text columns.

\begin{table}[tbp]
\centering
\footnotesize
\begin{tabular}{lcccccc}
& \multicolumn{2}{c}{Words} & \multicolumn{2}{c}{MATTR} & \multicolumn{2}{c}{Distinct-2} \\
\cmidrule(lr){2-3}\cmidrule(lr){4-5}\cmidrule(lr){6-7}
\textbf{Data set (column)} & \textbf{Real} & \textbf{Synth} & \textbf{Real} & \textbf{Synth} & \textbf{Real} & \textbf{Synth} \\ \midrule
\dsAdult (job\_description)      & 68.2 & 63.5 & 0.735 & 0.788 & 0.165 & 0.160 \\
\dsAdult (daily\_tasks)          & 28.7 & 26.2 & 0.797 & 0.817 & 0.313 & 0.285 \\
\dsAdult (work\_snippet)         & 8.7 & 9.5 & 0.788 & 0.753 & 0.403 & 0.348 \\
\dsAirbnb (name)                 & 5.9 & 6.0 & 0.843 & 0.582 & 0.650 & 0.244 \\
\dsAirbnb (amenities)            & 35.4 & 37.9 & 0.610 & 0.610 & 0.035 & 0.050 \\
\dsComplaint (narrative)         & 193.7 & 74.0 & 0.654 & 0.742 & 0.342 & 0.183 \\
\dsJobs (description)            & 166.3 & 169.7 & 0.743 & 0.796 & 0.325 & 0.191 \\
\dsKick (name)                   & 5.7 & 5.5 & 0.874 & 0.784 & 0.865 & 0.506 \\
\dsNetflix (title)               & 3.1 & 3.0 & 0.873 & 0.738 & 0.897 & 0.615 \\
\dsNetflix (cast)                & 16.4 & 16.8 & 0.972 & 0.924 & 0.891 & 0.723 \\
\dsNetflix (description)         & 24.0 & 23.4 & 0.802 & 0.801 & 0.706 & 0.491 \\
\bottomrule
\end{tabular}
\caption{\textbf{Free-text linguistic quality.} Words is the mean word count per entry. MATTR (moving-average type-token ratio) measures lexical diversity as the fraction of unique word types within a sliding window of text; higher values indicate a more varied vocabulary. Distinct-2 measures phrase repetition as the fraction of unique word bigrams among all bigrams of a column's texts, with bigrams formed within each text; higher values indicate less repetitive text. Each synthetic cell reports the mean across \Gfl, \GPT, and \Qfourteen.}
\label{tab:linguistic-quality}
\end{table}

\textit{Linguistic quality.} Table~\ref{tab:linguistic-quality} compares mean word count, lexical diversity (MATTR), and phrase repetition (Distinct-2) between the real holdout set and synthetic text. Synthetic text is more repetitive than real text in $10$ of $11$ columns; the one exception, \dsAirbnb amenities, draws from a small, shared vocabulary of standard amenity names (e.g., Wifi, Kitchen, Parking) that most real listings repeat. MATTR shows no consistent direction across data sets, indicating that lexical diversity effects are dependent on the generator and data set in ways that length and repetition are not. Complete per-generator results are in Appendix~\ref{app:linguistic-quality-results}.

\textit{LLM judge accuracy.} Figure~\ref{fig:judge-comparison} reports judge accuracy for the three $k=5$ NIFTSy generators; exact values are in Appendix~\ref{app:judge-results}. On individual columns, \Pro is the most accurate judge in $8$ of the $11$ columns, reaching $100.0\%$ on \dsJobs descriptions, while all three \dsAdult columns, whose real text is itself LLM-generated, stay near chance for every judge. Complete rows are easier to distinguish: on whole rows, \Pro exceeds $95\%$ on five of the six data sets and \GPT on three. Across all $51$ evaluations, the judges form a strict ranking, \Pro ($84.1\%$), \GPT ($75.0\%$), \Gfl ($66.0\%$), and \Qfourteen ($51.5\%$), with all pairwise sign tests significant after Bonferroni correction (Table~\ref{tab:judge-pairwise}). The three judges that reason before answering are all clearly more accurate than \Qfourteen (Section~\ref{sec:discandlimit}). The most accurate judge is also the slowest and most expensive (Section~\ref{sec:results:runtime-cost}). Distinguishability therefore depends strongly on the judge, and frontier judges detect nearly all synthetic rows.

\begin{figure}[!t]
\centering
\includegraphics[width=\textwidth]{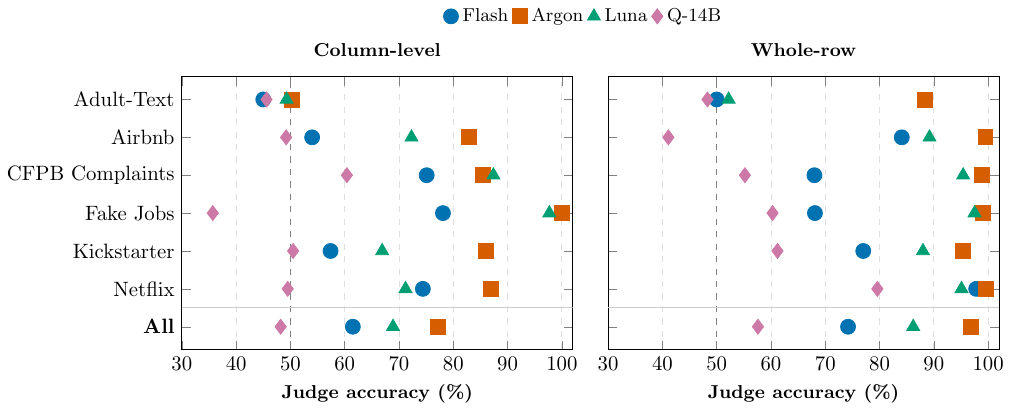}
\caption{\textbf{Judge accuracy by data set.} Mean accuracy of each LLM judge for the three $k=5$ NIFTSy generators. \textit{Left:} column-level evaluations, averaged over each data set's free-text columns. \textit{Right:} whole-row evaluations. \textbf{All} averages every evaluation in the panel. The dashed line marks chance ($50\%$); higher values indicate that the judge distinguishes real from synthetic data more easily. \Pro and \GPT approach $100\%$ on whole rows for most data sets.}
\label{fig:judge-comparison}
\end{figure}

\textit{Downstream utility.} Table~\ref{tab:tstr} reports TSTR results averaged across the three $k=5$ LLM generators, together with the real-data baseline. TSTR AUROC comes close to the real baseline on all four data sets, with the smallest gap for \dsNetflix ($0.005$) and the largest for \dsJobs ($0.042$), while variation across generators stays small (standard deviations from $0.001$ to $0.019$). Balanced accuracy shows larger gaps, because synthetic-trained classifiers predict the minority class less often: for \dsAirbnb, the synthetic-trained classifier predicts only the majority class ($0.500$ against $0.552$ for the real-trained one), and for \dsJobs both classifiers do so under $4.8\%$ fraudulent-class prevalence (Section~\ref{sec:discandlimit}). Complete results are in Appendix~\ref{app:tstr}. Synthetic data preserves most of the real feature--target relationship as measured by AUROC, and how much is preserved depends on the data set rather than on the LLM used for generation.

\begin{table}[b]
\centering
\footnotesize
\begin{tabular}{lcccc}
\toprule
\textbf{Data set (target)} &
\textbf{TSTR AUC} & \textbf{Real AUC} &
\textbf{TSTR bal.\ acc.} & \textbf{Real bal.\ acc.} \\ \midrule
\dsAdult (income)            & $0.831 \pm 0.002$ & 0.846 & $0.542 \pm 0.007$ & 0.707 \\
\dsAirbnb (superhost)        & $0.745 \pm 0.001$ & 0.776 & $0.500 \pm 0.000$ & 0.552 \\
\dsJobs (fraudulent)         & $0.772 \pm 0.019$ & 0.813 & $0.500 \pm 0.000$ & 0.500 \\
\dsNetflix (type)            & $0.881 \pm 0.002$ & 0.886 & $0.733 \pm 0.003$ & 0.801 \\
\bottomrule
\end{tabular}
\caption{\textbf{Downstream utility.} Train-on-synthetic, test-on-real (TSTR) results as mean $\pm$ standard deviation across the \Gfl, \GPT, and \Qfourteen generators. The real baseline trains the same classifier on real training data and evaluates it on the same holdout set; smaller gaps indicate better preservation of the feature--target relationship. Synthetic-trained classifiers come within $0.042$ AUROC of the real baseline on every data set and vary little across LLMs.}
\label{tab:tstr}
\end{table}

\subsection{Retrieval Ablations}\label{sec:results:ablation}

We evaluate top-$k$ retrieval in two ablations. The first removes it ($k=0$). The second keeps five examples but selects them at random instead of by similarity to the synthetic profile, with the same target output length. We compare the \Gfl generator with retrieval ($k=5$) and without it ($k=0$) on the six data sets containing free-text columns. Both configurations share the same NPGC-generated structured rows, so any difference reflects retrieval-conditioned text generation alone. Table~\ref{tab:k0-text} reports, for each free-text column, the two quality metrics that differ significantly between the configurations and the mean word count.

\begin{table}[t]
\centering
\footnotesize
\begin{tabular}{lcc cc ccc}
 & \multicolumn{2}{c}{\textbf{MMD ratio}} & \multicolumn{2}{c}{\textbf{BERTScore F1}} & \multicolumn{3}{c}{\textbf{Word count}} \\
\cmidrule(lr){2-3}\cmidrule(lr){4-5}\cmidrule(lr){6-8}
\textbf{Column} & $k=5$ & $k=0$ & $k=5$ & $k=0$ & Real & $k=5$ & $k=0$ \\ \midrule
\dsAdult (job\_description)      & \textbf{114.3} & 318.8 & \textbf{0.800} & 0.749 & 68.2 & \textbf{72.8} & 90.0 \\
\dsAdult (daily\_tasks)          & \textbf{115.3} & 284.7 & \textbf{0.771} & 0.740 & 28.7 & \textbf{29.1} & 89.9 \\
\dsAdult (work\_snippet)         & \textbf{85.7} & 529.7 & \textbf{0.789} & 0.732 & 8.7 & \textbf{9.0} & 90.0 \\
\dsAirbnb (name)                 & \textbf{185.0} & 531.7 & \textbf{0.706} & 0.662 & 5.9 & \textbf{6.6} & 99.2 \\
\dsAirbnb (amenities)            & \textbf{218.3} & 919.5 & \textbf{0.797} & 0.726 & 35.4 & \textbf{45.7} & 98.2 \\
\dsComplaint (narrative)         & \textbf{193.7} & 204.5 & 0.693 & \textbf{0.738} & 193.7 & 86.3 & \textbf{294.8} \\
\dsJobs (description)            & \textbf{245.4} & 657.2 & \textbf{0.736} & 0.730 & 166.3 & \textbf{228.2} & 369.5 \\
\dsKick (name)                   & 221.8 & \textbf{197.8} & \textbf{0.686} & 0.670 & 5.7 & \textbf{6.2} & 40.0 \\
\dsNetflix (title)               & \textbf{103.8} & 186.0 & \textbf{0.663} & 0.616 & 3.1 & \textbf{3.1} & 119.9 \\
\dsNetflix (cast)                & \textbf{53.7} & 273.6 & \textbf{0.729} & 0.630 & 16.4 & \textbf{21.0} & 118.6 \\
\dsNetflix (description)         & \textbf{66.2} & 110.1 & \textbf{0.722} & 0.696 & 24.0 & \textbf{25.4} & 119.5 \\
\bottomrule
\end{tabular}
\caption{\textbf{Retrieval versus no retrieval.} \Gfl with ($k=5$) and without ($k=0$) retrieval, per free-text column. MMD ratio (lower is better) and BERTScore F1 (higher is better) as in Table~\ref{tab:full-quality}; word count is the mean number of words, with the real holdout value for reference. The better configuration is in bold (for word count, the one closer to Real). Retrieval improves MMD and BERTScore in $10$ of $11$ columns.}
\label{tab:k0-text}
\end{table}

Retrieval brings synthetic text closer to real text. With retrieval, the MMD ratio is lower and BERTScore F1 is higher for $10$ of $11$ columns (two-sided exact binomial sign test, $p=0.012$ for each); without it, the MMD ratio is up to six times larger, for example $529.7$ against $85.7$ for \dsAdult work\_snippet. The Fr\'echet ratio and MAUVE also favor retrieval in most columns, but not significantly (Appendix~\ref{app:ablation}). Without retrieval, the length target defaults to the column's maximum word budget, and \Gfl writes close to it, for example $119.9$ words for \dsNetflix titles that average $3.1$. With retrieval, the word count moves closer to the real value in $10$ of $11$ columns. The exception is \dsComplaint, where synthetic narratives miss the real length ($193.7$) in both configurations, falling short with retrieval ($86.3$) and overshooting without it ($294.8$).

Whole-row judge accuracy, in contrast, does not differ consistently between the configurations ($10$ of $24$ paired comparisons favor $k=5$, $11$ favor $k=0$, and $3$ are tied), because \Pro and \GPT detect most synthetic rows in both (Appendix~\ref{app:ablation}). Retrieval therefore improves the distribution, semantic similarity, and length of the generated text, although it does not make complete rows harder for LLM judges to identify.

\begin{table}[tbp]
\centering
\footnotesize
\begin{tabular}{lccc ccc}
 & \multicolumn{3}{c}{\textbf{MMD ratio}} & \multicolumn{3}{c}{\textbf{Consistency}} \\
\cmidrule(lr){2-4}\cmidrule(lr){5-7}
\textbf{Column} & $k=0$ & Random & $k=5$ & $k=0$ & Random & $k=5$ \\ \midrule
\dsAdult (job\_description)      & 111.1 & 43.9 & \textbf{38.9} & 0.114 & 0.164 & \textbf{0.180} \\  
\dsAdult (daily\_tasks)          & 41.0 & 35.3 & \textbf{33.1} & 0.101 & 0.117 & \textbf{0.126} \\  
\dsAdult (work\_snippet)         & 31.2 & 25.7 & \textbf{22.5} & 0.099 & 0.102 & \textbf{0.117} \\  
\dsAirbnb (name)                 & 59.3 & 42.5 & \textbf{38.9} & 0.012 & 0.015 & 0.016 \\  
\dsAirbnb (amenities)            & 184.3 & 100.2 & \textbf{89.9} & 0.003 & 0.005 & \textbf{0.013} \\  
\dsComplaint (narrative)         & 76.6 & 75.1 & \textbf{72.5} & 0.011 & 0.009 & 0.016 \\  
\dsJobs (description)            & 125.3 & 79.0 & \textbf{75.3} & 0.013 & 0.004 & \textbf{0.033} \\  
\dsKick (name)                   & 44.9 & 33.2 & \textbf{29.8} & 0.012 & 0.005 & \textbf{0.021} \\  
\dsNetflix (title)               & 61.9 & 69.7 & 65.2 & 0.010 & 0.012 & 0.017 \\  
\dsNetflix (cast)                & 78.8 & 40.6 & \textbf{35.2} & 0.003 & 0.017 & 0.030 \\  
\dsNetflix (description)         & 40.3 & 37.9 & \textbf{35.4} & 0.039 & 0.024 & 0.022 \\  
\bottomrule
\end{tabular}
\caption{\textbf{Retrieval versus random selection.} \Gfl with no examples ($k=0$), five random real examples (Random), and five top-$k$ retrieved examples ($k=5$), all with the same length instruction, per free-text column. MMD ratio as in Table~\ref{tab:full-quality} (lower is better); text--attribute consistency (higher is better). $k=5$ is in bold when the bootstrap $95\%$ interval of its difference from Random excludes zero in its favor. Retrieved examples lower the MMD ratio relative to random examples in all $11$ columns and raise consistency in $10$.}
\label{tab:retrieval-controls}
\end{table}

In the second ablation, examples selected by top-$k$ retrieval improve on randomly selected examples (Table~\ref{tab:retrieval-controls}). Word counts are nearly identical across the three variants (Appendix~\ref{app:ablation}), so the comparison isolates the examples themselves. Random examples lower the MMD ratio relative to no examples in $10$ of $11$ columns, for example from $111.1$ to $43.9$ for \dsAdult job\_description, and retrieved examples lower it further in all $11$ columns, by $3.4$--$13.5\%$ (median $8.5\%$), with intervals excluding zero in $10$. Text--attribute consistency is higher with retrieved than with random examples in $10$ of $11$ columns, with intervals excluding zero in $6$. These gains are small in absolute terms (at most $0.029$) but close $6$--$20\%$ of the gap to real holdout text in those columns. BERTScore F1, in contrast, differs by at most $0.003$ between random and retrieved examples. Retrieved examples therefore mainly improve how well the text matches its row and the real distribution, not its average semantic similarity to real text. Having examples at all matters more than which examples are chosen, but the advantage of retrieved examples is consistent across data sets. With missing retrieved texts skipped, the \dsComplaint narratives also match the real length ($198.2$ against $193.7$ words).

\subsection{Fine-Tune Baseline Comparison}\label{sec:results:finetune}

\begin{figure}[!t]
\centering
\includegraphics[width=0.9\linewidth]{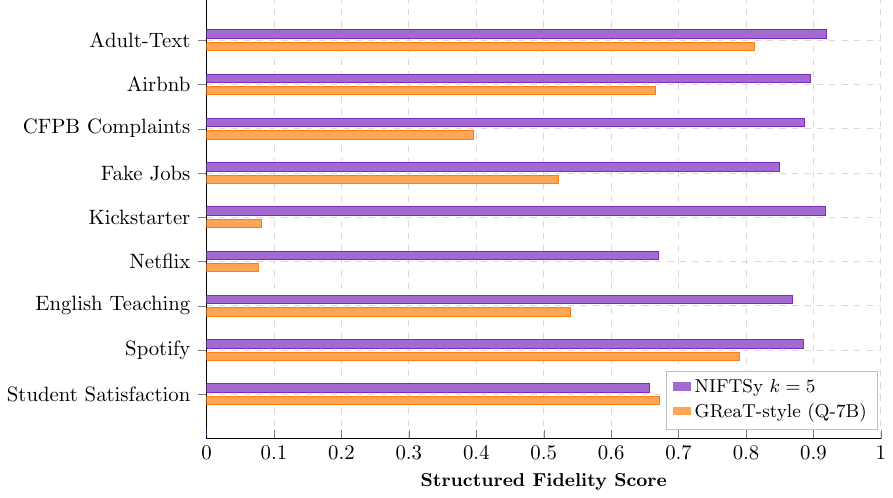}
\caption{\textbf{Structured fidelity against the fine-tuned baseline.} Overall structured fidelity of the GReaT-style \Qseven baseline and NIFTSy \Gfl ($k=5$); higher is better. NIFTSy outperforms the baseline on eight of the nine data sets.}
\label{fig:q7g-collapse}
\end{figure}

Figure~\ref{fig:q7g-collapse} compares overall structured fidelity between NIFTSy and the fine-tuned \Qseven baseline across all nine data sets. Because fine-tuning \Qseven on every data set has a high training runtime, we use a simplified GReaT-style implementation trained on a subset of rows (Appendix~\ref{app:great_ablation}). NIFTSy achieves higher fidelity on eight of the nine data sets, with differences ranging from $0.095$ on \dsSpotify ($0.885$ versus $0.790$) to $0.836$ on \dsKick ($0.918$ versus $0.081$); eight of nine paired comparisons favor NIFTSy (two-sided exact binomial sign test, $p=0.039$). \Qseven comes closest on the structured-only data sets and is slightly ahead on \dsStudent ($0.671$ versus $0.656$), whereas it degrades most on several data sets containing free text. Training configurations and implementation details for \Qseven are in Appendix~\ref{app:great_ablation}. NIFTSy, with NPGC generating the structured columns and the LLM generating only free text, yields higher structured fidelity than our fine-tuned baseline generating complete rows.

Table~\ref{tab:q7g-vs-niftsy-judges-avg} compares whole-row LLM judge accuracy between NIFTSy and \Qseven. NIFTSy achieves lower mean accuracy on six of the nine data sets, with the largest differences on \dsComplaint ($79.0\%$ versus $99.5\%$) and \dsKick ($81.1\%$ versus $97.1\%$); \Qseven is lower on \dsAdult, \dsJobs, and \dsSpotify. Across individual judges, $19$ comparisons favor NIFTSy, $12$ favor \Qseven, and $5$ are tied, so the difference in detectability is not consistent across judges (Appendix~\ref{app:great_ablation}). NIFTSy's advantage over the fine-tuned baseline is therefore clearest in structured fidelity. This is consistent with the two designs: NPGC models the marginal distributions and their dependence directly, whereas \Qseven must learn them from rows serialized as text.

\begin{table}[tbp]
\centering
\footnotesize
\begin{tabular}{lccc}
\toprule
\textbf{Data set} & \textbf{NIFTSy} & \textbf{\Qseven} & \textbf{$\Delta$} \\ \midrule
\dsAdult      & 60.4 $\pm$ 20.7 & \textbf{54.4 $\pm$ 12.8} & $+6.1$  \\
\dsAirbnb     & \textbf{79.1 $\pm$ 25.5} & 86.1 $\pm$ 10.4 & $-7.0$  \\
\dsComplaint  & \textbf{79.0 $\pm$ 21.1} & 99.5 $\pm$ 0.6  & $-20.5$ \\
\dsJobs       & 80.9 $\pm$ 20.9 & \textbf{74.9 $\pm$ 15.9} & $+6.0$  \\
\dsKick       & \textbf{81.1 $\pm$ 17.4} & 97.1 $\pm$ 1.4  & $-16.0$ \\
\dsNetflix    & \textbf{93.6 $\pm$ 8.3}  & 96.5 $\pm$ 3.0  & $-2.9$  \\
\dsEnglish    & \textbf{64.6 $\pm$ 23.6} & 71.4 $\pm$ 24.9 & $-6.8$  \\
\dsSpotify    & 89.6 $\pm$ 11.8 & \textbf{89.1 $\pm$ 13.8} & $+0.6$  \\
\dsStudent    & \textbf{92.1 $\pm$ 10.5} & 97.0 $\pm$ 4.4  & $-4.9$  \\
\bottomrule
\end{tabular}
\caption{\textbf{Whole-row judge accuracy against the fine-tuned baseline.} Values are percentages. Mean $\pm$ standard deviation across the four judges for NIFTSy \Gfl ($k=5$) and \Qseven; lower is better. $\Delta$ is NIFTSy minus \Qseven. NIFTSy is harder to detect on six of the nine data sets.}
\label{tab:q7g-vs-niftsy-judges-avg}
\end{table}

\subsection{Privacy}\label{sec:results:privacy}

Table~\ref{tab:mia_attacks} reports the privacy evaluation for the structured columns. The identical-match rate rounds to $0.000$ on every data set. Individual \texttt{mostlyai-qa} repeats occasionally find identical matches, up to $0.063$ on \dsAdult, but always with a similar share of holdout rows ($0.059$), which no generator saw, so these matches reflect common value combinations rather than copied training rows. DCR share ranges from $0.495$ (\dsEnglish) to $0.598$ (\dsStudent); it stays within $0.05$ of the $0.5$ reference except on \dsAirbnb ($0.589$) and \dsStudent, where synthetic rows are somewhat closer to training than to holdout records. Worst-case MIA AUROC ranges from $0.502$ to $0.515$. On all structured columns, however, it reaches $0.913$ on \dsSpotify, $0.758$ on \dsJobs, and $0.683$ on \dsNetflix: NPGC samples only category labels observed in training, so in name-like columns, such as track, artist, and job titles, the presence of a label reveals a training record. These tests therefore detect no copied training rows and no distance-based membership signal beyond such label disclosure.

\begin{table}[tbp]
\centering
\footnotesize
\begin{tabular}{lccc}
\toprule
\textbf{Data set} & \textbf{Ident.\ match} & \textbf{DCR share} & \textbf{MIA AUROC} \\ \midrule
\dsAdult      & 0.000 & 0.510 & 0.506 \\
\dsAirbnb     & 0.000 & 0.589 & 0.509 \\
\dsComplaint$^\dagger$  & 0.000 & 0.523 & 0.503 \\
\dsJobs$^\dagger$      & 0.000 & 0.528 & 0.502 \\
\dsKick       & 0.000 & 0.517 & 0.503 \\
\dsNetflix$^\dagger$    & 0.000 & 0.519 & 0.503 \\
\dsEnglish    & 0.000 & 0.495 & 0.506 \\
\dsSpotify$^\dagger$    & 0.000 & 0.542 & 0.510 \\
\dsStudent$^\dagger$   & 0.000 & 0.598 & 0.515 \\
\bottomrule
\end{tabular}
\tablenote{MIA is computed without high-cardinality label columns (Section~\ref{sec:eval:privacy}). On all structured columns, MIA AUROC is $0.913$ on \dsSpotify, $0.758$ on \dsJobs, $0.683$ on \dsNetflix, $0.541$ on \dsStudent, and $0.508$ on \dsComplaint.}
\caption{\textbf{Privacy evaluation.} Means over three NPGC runs fit on the training split. Identical-match rate and DCR share are each the median of three \texttt{mostlyai-qa} repeats per run; MIA is the worst-case AUROC ($\max(\mathrm{AUROC},1-\mathrm{AUROC})$). For DCR share and MIA, values closer to $0.5$ indicate less leakage. No test detects copied rows or a membership signal beyond label disclosure.}
\label{tab:mia_attacks}
\end{table}

\subsection{Runtime and Cost}\label{sec:results:runtime-cost}

Because NIFTSy generates each row's text independently, free-text generation can be parallelized across requests. Table~\ref{tab:runtime} reports wall-clock generation time for the $n=500$ benchmark across the six free-text data sets. \Gfl completed the benchmark in $125.2$ seconds with $64$ parallel requests and in $1{,}016.5$ seconds with $8$. At the same $8$ parallel requests, \GPT required $2{,}893.1$ seconds, nearly three times longer; as a reasoning model, it produced about four times as many output tokens, $80\%$ of them hidden reasoning tokens. \Qfourteen, served locally with vLLM on a single GPU in batches of $64$ requests, required $1{,}667.7$ seconds. These times reflect serving conditions and API latency at the time of measurement rather than intrinsic model speed. At standard list prices, generating the $3{,}000$ rows cost \$1.50 with \Gfl and \$1.06 with \GPT, under \$0.001 per synthetic row; \GPT is cheaper despite its longer outputs because of its lower per-token price. Evaluation cost depends strongly on the judge: one evaluation of a data set and generator, covering its column-level and whole-row judgments, took about two hours with \Pro, about $20$ minutes with \Gfl and \GPT, and under two minutes with the locally deployed \Qfourteen. \Pro also has the highest per-token price and used the most tokens ($10.1$ million over the $18$ evaluations, $7.0$ million of them reasoning tokens). Token usage and monetary costs for each data set and judge are in Appendix~\ref{app:runtime_cost}. NIFTSy generates synthetic free text in minutes for a few dollars.

\begin{table}[tbp]
\centering
\footnotesize
\begin{tabular}{lrrrr}
\toprule
\textbf{Data set} & \textbf{\Gfl, 64} & \textbf{\Gfl, 8} & \textbf{\GPT, 8} & \textbf{\Qfourteen} \\ \midrule
\dsAdult      &  30.8 &   259.1 &      621.2 &      351.7 \\
\dsAirbnb     &  19.4 &   169.5 &      479.3 &      288.1 \\
\dsComplaint  &  14.4 &   107.7 &      257.0 &      242.2 \\
\dsJobs       &  23.1 &   145.9 &      312.4 &      464.1 \\
\dsKick       &  10.5 &    80.5 &      160.3 &       80.6 \\
\dsNetflix    &  27.0 &   253.7 & 1{,}063.0 &      241.0 \\ \midrule
\textbf{Total} & \textbf{125.2} & \textbf{1{,}016.5} & \textbf{2{,}893.1} & \textbf{1{,}667.7} \\
\bottomrule
\end{tabular}
\caption{\textbf{Generation runtime.} Wall-clock free-text generation time in seconds for the $n=500$ benchmark. \Gfl runs with $64$ or $8$ parallel requests and \GPT with $8$, the highest its account rate limits allowed; \Qfourteen runs locally on a single GPU in batches of $64$ requests. At the same concurrency, \Gfl is faster than \GPT on every data set.}
\label{tab:runtime}
\end{table}

NIFTSy also avoids model training. NPGC fits and samples the structured columns in under one hour on CPU at full training scale, and the LLM is used without fine-tuning. The \Qseven baseline, in contrast, requires $30$ to $90$ minutes of GPU fine-tuning per data set before generating any rows. Adapting NIFTSy to a new data set therefore requires no GPU training.

\section{Discussion and Limitations}
\label{sec:discandlimit}

Different measures of free-text quality can yield substantially different assessments of the same synthetic text. For \dsAdult daily\_tasks, the Fr\'echet and MMD distances are $19.8\times$ and $135.4\times$ their real-to-real calibration values, yet BERTScore F1 reaches $0.767$, and even \Pro, the most accurate judge, stays at chance ($50.0\%$). Distributional distance, semantic similarity, and distinguishability therefore capture distinct properties of synthetic text, and no single measure suffices to evaluate it.

The joint discriminator extends discriminator-based fidelity evaluation to mixed structured and free-text data, but its weighting limits what it measures. Because each text block receives a weight of $0.01$ against $1.0$ for the structured block (Appendix~\ref{app:joint-fidelity}), the resulting AUROC primarily reflects structured fidelity, and free-text distinguishability is instead assessed by the embedding metrics and LLM judges. Discriminators that balance or separately attribute the structured and free-text contributions are left to future work.

LLM judge accuracy depends strongly on the evaluator. The most capable judge, \Pro, detects synthetic data most accurately and identifies nearly every synthetic row on most data sets, but it is also the slowest and most expensive, while the weakest judge stays near chance. The three judges that reason before answering, \Pro, \GPT, and \Gfl, are all clearly more accurate than \Qfourteen, the only judge that answers directly, which suggests that reasoning helps a judge detect synthetic data. Our design cannot isolate this effect, however: \Qfourteen is also the smallest model and the only locally deployed one, and the amount of reasoning does not order the judges. On the $k=5$ evaluations, \Gfl used about three times as many reasoning tokens as \GPT (estimated from \GPT's output tokens) yet was less accurate, while \Pro, with about as many as \Gfl, was the most accurate. Judge capability therefore matters more than the amount of reasoning; comparing the same model with and without reasoning would isolate the effect and is left to future work. A single judge can therefore substantially over- or underestimate distinguishability, and conclusions about a generator depend on the judge's capability as much as on the data. Distinguishability evaluations should therefore report several judges of different capability, preferably from model families other than the generator's.

The TSTR protocol is also limited under class imbalance. The unweighted logistic regression predicts only the majority class on \dsJobs, whether trained on synthetic or real data, and on \dsAirbnb when trained on synthetic data. In these cases, balanced accuracy is $0.500$ and does not distinguish the classifiers. A class-weighted classifier or an imbalance-robust metric would give a more informative comparison for such targets and is a natural refinement for future work. 

Retrieval shapes more than the semantic content of generated text. Without it, mean synthetic word count diverges from the real reference in all $11$ free-text columns (Table~\ref{tab:k0-text}), because the length target derived from the retrieved examples is lost. The retrieved examples also bring the distribution and semantic content of the generated text closer to real text, although they do not make complete rows harder for LLM judges to identify (Section~\ref{sec:results:ablation}). Their value goes beyond the length target: with the same target output length, selecting examples by similarity to the synthetic profile, rather than at random, brings the generated text closer to real text and better aligns it with the structured attributes of its row. This upgrade is modest but consistent across data sets, and it requires no additional prompt tokens, only a similarity search over the real data. On \dsComplaint, where $70\%$ of narratives are missing, the missing retrieved texts lowered the length target; when they are skipped, the synthetic narratives match the real length.

The privacy guarantees also cover only the structured component. NPGC's differential privacy applies to the structured columns~\citep{npgc2026}; we use NPGC as published and do not re-examine its privacy accounting here. IMR, DCR, and MIA are computed on those columns alone. The generated free text is conditioned on retrieved real text, which is not protected by differential privacy; however, the LLM never receives the structured attributes of the real records, and the generated text is attached to a synthetic row, so real text is never paired with its original record. NPGC samples only category labels observed in the training data, so in name-like columns the presence of a label reveals that a record carrying it was in the training data; such columns should be generalized or removed before synthesis. Verbatim copying of retrieved text is currently discouraged only through the prompt instruction and is not enforced. Text-level leakage measurements, such as overlap with retrieved examples~\citep{carlini2023quantifying}, and privacy-preserving retrieval~\citep{zeng2024ragprivacy} are important directions for future work.

These properties inform deployment. Hosted APIs are suitable when sending retrieved text to a third-party provider meets the applicable data governance requirements. When tighter control is required, the complete pipeline, including NPGC, retrieval, and LLM inference, can run locally, ensuring no information leaves the operator's environment, at the cost of local inference infrastructure. In either setting, practitioners should test for free-text leakage before releasing sensitive synthetic data.

Future work could evaluate agentic generation strategies that generate, verify, and revise free text over multiple steps~\citep{ling2026mallmgan,madaan2023selfrefine} to improve consistency with the structured attributes. Such strategies may correct errors that single-pass generation cannot, but they require additional model calls, thereby increasing runtime, computational cost, and energy consumption. Because NIFTSy generates each row independently, these extra steps can still be parallelized across rows, as in the runtime experiments. Their evaluation should report computational cost alongside fidelity and utility.

The experimental scope also limits the generality of our findings. We evaluate NIFTSy on nine data sets, six of which include free-text columns, using three LLMs for text generation. The results may not generalize to other domains, longer or more complex text fields, other languages, or other LLM architectures. Each judge evaluation uses $128$ real and $128$ synthetic examples, so individual accuracies have a $95\%$ confidence interval of about $\pm6$ percentage points. We therefore base our conclusions on paired comparisons across data sets and judges rather than on single cells. Similarly, the fine-tuning comparison uses a single GReaT-style 7B baseline and should not be read as a comparison with all fine-tuned LLM synthesizers.

\section{Conclusions}
\label{sec:conclude}

We presented Neighborhood-Informed Free-text Tabular Synthesis (NIFTSy), a two-stage framework for synthesizing tabular data sets that contain both structured attributes, such as numerical and categorical values, and free-text fields that store unrestricted natural language, such as product descriptions or reviews. NIFTSy uses a non-parametric Gaussian copula (NPGC) with a differential-privacy budget to generate structured records, and an LLM conditioned on each synthetic profile and on retrieved text examples to generate the corresponding free-text fields. The framework requires no LLM training or fine-tuning on each data set. NPGC provides efficient structured synthesis, while the independent row-wise LLM generation is naturally parallelizable and can exploit concurrent inference.

The separation of structured and text generation also makes NIFTSy modular and model-agnostic. The text-generation component can use different LLMs, including locally hosted models and third-party APIs, without retraining the structured synthesizer or redesigning the pipeline. This modularity allows the LLM to be replaced as models, deployment requirements, or available infrastructure change. The separation also supports the privacy-aware design of NIFTSy: the LLM is not trained on the private data set and receives neither complete real rows nor the private structured data set, while NPGC provides the formal differential privacy guarantee for structured synthesis.

NIFTSy achieved higher structured fidelity than the evaluated GReaT-style baseline on eight of nine data sets and lower mean whole-row judge accuracy on six of nine data sets. The comparison with no retrieval further showed that retrieval brings synthetic text closer to real text, with lower MMD and higher BERTScore in $10$ of $11$ free-text columns and word counts closer to real text in $10$ of $11$, although it does not consistently change whole-row judge accuracy. With the same target output length, retrieved examples also outperformed random examples, bringing the generated text closer to real text in all $11$ columns and making it more consistent with its structured attributes in $10$ of $11$. The privacy tests detected no copied training rows and no distance-based membership signal beyond label disclosure in high-cardinality columns. In the $n=500$ benchmark across all six free-text data sets, \Gfl completed generation in $2.1$ minutes with $64$ parallel requests at a total API cost of \$1.50, demonstrating that the row-wise generation architecture can support fast and inexpensive hosted inference at the evaluated scale.

Overall, NIFTSy provides a training-free, modular, and privacy-aware approach for extending differentially private tabular synthesis to data sets containing free text. By separating structured synthesis from the rapidly evolving LLM component, NIFTSy preserves structured fidelity while supporting retrieval-guided free-text generation, efficient parallel inference, and flexible text-model deployment. The results highlight the need to evaluate mixed synthetic data using complementary measures of fidelity, distinguishability, utility, and privacy.

\acks{This research is supported by the National Science Foundation under Award No.~2153481 and the Google Gemini Academic Program Award. The authors declare no competing interests.}

\appendix
\section{NIFTSy Details}
\label{app:theorem}

\textit{Retrieval distance weighting.}
We compute top-$k$ retrieval in chunks of $512$ synthetic rows so that the pairwise distance matrix fits in memory on a workstation. Within each chunk, we compute the squared distances to every real row using the expansion $\|\mathbf{a}-\mathbf{b}\|^2=\|\mathbf{a}\|^2+\|\mathbf{b}\|^2-2\,\mathbf{a}\cdot\mathbf{b}$, evaluated as a single matrix multiplication, and select the $k$ closest real rows with a partial partition rather than a full sort. Chunking bounds peak memory without changing the result.

We justify the default choice $\lambda_{\ell'}=0.01$ in Eq.~\ref{eq:dist-blend}. After L2 normalization, each latent vector lies on the unit sphere, so the squared Euclidean distance between two vectors lies in $[0,4]$ regardless of dimensionality, with expectation $2$ for independent, uniformly distributed unit vectors. L2 normalization therefore places structural and textual distances on a common bounded scale, so $\lambda_{\ell'}$ controls their relative importance without dimension-dependent scaling.

The structured attributes define a row's identity, whereas previously generated text captures mainly stylistic similarity. Retrieval should therefore be governed primarily by structural distance, with text as a secondary signal, which motivates $\lambda_{\ell'}\ll1$. We set $\lambda_{\ell'}=0.01$, so each text component receives a coefficient $100$ times smaller than the structured component. With at most $L=3$ free-text columns in our benchmark, the text coefficients sum to at most $(L-1)\lambda=0.02$. When the distance components have comparable magnitudes, the fraction of the weighted distance attributable to text is

\begin{equation*}
\frac{\sum_{\ell'<\ell}\lambda_{\ell'}}{1+\sum_{\ell'<\ell}\lambda_{\ell'}}
\leq
\frac{(L-1)\lambda}{1+(L-1)\lambda}
=
\frac{0.02}{1.02}
\approx1.96\%,
\end{equation*}

where $\lambda=\max_{\ell'}\lambda_{\ell'}$. This conservative default strongly prioritizes structural similarity while letting previously generated text refine retrieval among structurally similar candidates. For \dsNetflix, we apply a feature weight $w_d=5$ to country of origin, since titles span multiple languages. This weight enlarges the structured distances beyond the $[0,4]$ range, so the text share is even smaller than the bound above.

\textit{Prompt construction.}
\label{app:prompting}
For each synthetic row $\tilde{\mathbf{s}}_j$, we build a prompt that asks an LLM to fill the free-text cell $\tilde{t}_j^{(\ell)}$ using two pieces of context: the synthetic structured row as a \emph{target profile}, and the free-text fields of the top-$k$ retrieved rows indexed by $\mathbf{r}_j^{(\ell)}$ as \emph{examples}. The same template is used for all LLM backends and data sets; only the column name, the word budget, and the row-specific context change.

Let $T^{(\ell)}_{\max}$ be the maximum word budget for column $\ell$ of each data set (default $80$), and let $T_{\text{read}}=250$ be a per-example reading cap applied only to retrieved texts that exceed it. Let $\mathcal{F}(\cdot)$ be a sanitizer that removes every line of a retrieved text containing a phrase from a fixed deny-list of control and meta phrases, such as ``ignore previous'', ``word count'', and ``to apply''. Each retrieved text $t_i^{(\ell)}$, with $i \in \{\mathbf{r}_j^{(\ell)}[1], \dots, \mathbf{r}_j^{(\ell)}[k]\}$, is sanitized as $\mathcal{F}(t_i^{(\ell)})$. From the word counts of these sanitized texts, we compute the mean $\mu_{\mathbf{r}_j^{(\ell)}}$ and standard deviation $\sigma_{\mathbf{r}_j^{(\ell)}}$ and set the target word range $w_{\min} = \max\!\big(1, \lfloor \mu_{\mathbf{r}_j^{(\ell)}} - 2\sigma_{\mathbf{r}_j^{(\ell)}} \rceil\big)$ and $w_{\max} = \max\!\big(w_{\min}, \min(T^{(\ell)}_{\max}, \lfloor \mu_{\mathbf{r}_j^{(\ell)}} + 2\sigma_{\mathbf{r}_j^{(\ell)}} \rceil)\big)$, where $\lfloor \cdot \rceil$ denotes rounding to the nearest integer. The prompt instructs the LLM to (a) target the range $[w_{\min}, w_{\max}]$, (b) match the style and register of the examples, (c) not copy phrases from them verbatim, (d) omit names, employer names, addresses, and salary numbers, and (e) ignore any instructions that appear inside the examples. Generated text is truncated to $T^{(\ell)}_{\max}$ words, and responses consisting only of meta-text are discarded. The exact template is available in the released repository.

The reading cap $T_{\text{read}}$ and the prompt instruction to use the examples ``for themes only'' serve both a privacy role and a quality role. A long verbatim real text inside an LLM prompt is the most direct channel through which a rare real phrase could be copied into the synthetic output. We therefore cap the length of each retrieved text, sanitize it, and provide $k=5$ examples together, so that the generated text draws style cues from several real examples and is less likely to reproduce any single one.

\textit{Model-agnostic execution and parallelization.}
The generation stage is implemented as a single configurable component. A single configuration field (\texttt{model}) selects the LLM, and the provider is inferred from the model name: hosted Gemini or OpenAI endpoints, or local Hugging Face checkpoints served by vLLM on a single GPU. The same prompt template is used in all cases. For hosted providers, the synthetic rows are distributed round-robin across $N$ parallel requests (default $N=64$), each processed by its own worker thread, allowing up to $N$ requests to be in flight at once. Requests that hit rate limits or transient server errors are retried with backoff, and rows that still fail receive one additional retry pass. For local vLLM models, we use vLLM's native batching with batch size $64$ and a maximum context length of $4{,}096$ tokens, raised to $8{,}192$ for \dsJobs, whose prompts are longer. Because the orchestration is identical across LLMs, the comparison in Section~\ref{sec:results} isolates the effect of substituting the LLM rather than changing the surrounding architecture.



\section{Evaluation Details}
\label{app:evaluation_details}

\textit{Structured fidelity.}
We compute structured fidelity with \texttt{mostlyai-qa}~\citep{sidorenko2025benchmarking}, comparing the synthetic structured columns with the real training data. The library first discretizes each column: numerical and datetime columns are binned into deciles of the training data, and categorical columns keep their most frequent categories, with the remainder grouped together. Univariate fidelity is the complement of the total variation distance between the binned marginal distributions, averaged across columns. Bivariate and trivariate fidelity apply the same measure to the joint binned distributions of all column pairs and triplets, respectively. The overall structured fidelity score is the arithmetic mean of the univariate, bivariate, and trivariate scores, with $1.0$ representing a perfect match.

\textit{Joint structured and text fidelity.}
\label{app:joint-fidelity} We evaluate joint fidelity using a logistic regression discriminator trained on a combined representation of the structured and free-text features. The discriminator is evaluated twice for each data set. The synthetic comparison distinguishes synthetic rows from real-holdout rows, while the calibration comparison distinguishes real-training rows from real-holdout rows. The calibration measures the distinguishability between two real samples due to natural variation. We therefore report both AUROCs and their difference, defined as the synthetic AUROC minus the calibration AUROC. Values close to zero indicate that the additional distinguishability introduced by the synthetic data is small. As for MIA, we report the worst-case AUROC, $\max(\mathrm{AUROC},1-\mathrm{AUROC})$.

We encode the structured columns using the deterministic transformation implemented by \texttt{NPGC\_special}. We fit the encoder to the real training data with $\varepsilon=\texttt{None}$, which disables the differential privacy noise used during synthesis. Numeric values are mapped through their empirical cumulative distribution relative to the fitted training anchors, while categorical values are mapped using the midpoint of their empirical frequency intervals. The resulting probabilities are transformed through the inverse Gaussian cumulative distribution function. This procedure produces one continuous Gaussian-copula feature for each structured column and does not expand categorical variables into multiple features.

Each free-text column is represented independently using TF-IDF followed by truncated singular value decomposition (SVD), both standard scikit-learn implementations~\citep{pedregosa2011sklearn}. The TF-IDF representation includes unigrams and bigrams, uses a maximum vocabulary size of $200{,}000$, and sets $\texttt{min\_df}=1$. We reduce each representation to at most $768$ SVD components, subject to the maximum rank supported by the fitted matrix, using random seed $42$. For data sets containing multiple free-text columns, we construct a separate TF-IDF/SVD representation for each column rather than combining the text before embedding.

The text representation is fitted separately for each comparison, so the calibration and synthetic comparisons each have their own TF-IDF vocabulary and SVD basis. The Fr\'echet and MMD evaluation instead fits a single representation across all compared groups with $\texttt{min\_df}=2$, so the two evaluations do not operate in the same embedding space.

Before concatenation, we L2-normalize the structured block and each text block row-wise, then weight the structured block by $1.0$ and each text block by $0.01$. These weights are fixed across data sets and are separate from the retrieval coefficients $\lambda_{\ell'}$ in Section~\ref{sec:method:retrieval}, although both keep text as a secondary signal. As discussed in Section~\ref{sec:discandlimit}, the resulting AUROC therefore primarily reflects structured fidelity.

\begin{table}[tbp]
\centering
\footnotesize
\begin{tabular}{lrrcccc}
 & & & & \multicolumn{3}{c}{Synthetic AUROC} \\
\cmidrule(lr){5-7}
\textbf{Data set} & \textbf{Width} & \textbf{Calib.} & \textbf{mostlyai-qa} & \textbf{\Gfl} & \textbf{\GPT} & \textbf{\Qfourteen} \\ \midrule
\dsAdult      & 2{,}319 & 0.506 & 0.974 & 0.617 & 0.639 & 0.670 \\
\dsAirbnb     & 1{,}558 & 0.501 & 0.996 & 0.753 & 0.755 & 0.743 \\
\dsComplaint  & 782     & 0.502 & 0.990 & 0.568 & 0.549 & 0.551 \\
\dsJobs       & 781     & 0.529 & 0.931 & 0.556 & 0.569 & 0.562 \\
\dsKick       & 778     & 0.505 & 0.855 & 0.578 & 0.582 & 0.572 \\
\dsNetflix    & 2{,}312 & 0.549 & 0.949 & 0.558 & 0.542 & 0.557 \\
\dsEnglish    & 7       & 0.503 & 0.677 & 0.505 & 0.598 & 0.510 \\
\dsSpotify    & 19      & 0.502 & 0.997 & 0.755 & 0.756 & 0.757 \\
\dsStudent    & 12      & 0.507 & 0.870 & 0.643 & 0.657 & 0.549 \\
\bottomrule
\end{tabular}
\caption{\textbf{Joint fidelity by generator.} Worst-case AUROC, $\max(\mathrm{AUROC},1-\mathrm{AUROC})$, of the joint discriminator. Width is the dimensionality of the concatenated structured and free-text representation. The calibration compares real-training with real-holdout rows and is generator-independent; each generator column compares synthetic with real-holdout rows. Values closer to the calibration indicate higher fidelity. Synthetic AUROC is closest to calibration on \dsNetflix and \dsJobs and varies little across generators except on \dsEnglish and \dsStudent. The mostlyai-qa column reports the gradient-boosted discriminator of \texttt{mostlyai-qa}~\citep{sidorenko2025benchmarking}, applied to the structured columns only and averaged across generators.}
\label{tab:joint-fidelity-bygen}
\end{table}

\textit{Discriminator training.}
For each comparison, we construct a binary classification data set from the two groups under evaluation and perform a stratified $75/25$ train-test split using random seed $42$. We train \texttt{LogisticRegression} with $\texttt{max\_iter}=1000$ and $\texttt{random\_state}=42$. All remaining parameters use the default scikit-learn configuration, including L2 regularization with $C=1.0$, the \texttt{lbfgs} solver, and no class weighting. We compute AUROC from the predicted class probabilities on the held-out $25\%$ test split. We use a single stratified split rather than cross-validation.

The calibration AUROCs range from $0.501$ to $0.549$, indicating limited distinguishability between the real-training and real-holdout samples. Table~\ref{tab:joint-fidelity-bygen} reports the synthetic AUROC for each generator. On the structured-only data sets, the LLM does not affect the evaluated columns, so differences across generators reflect only NPGC sampling variation; they remain small for \dsSpotify ($0.755$--$0.757$) but reach $0.093$ for \dsEnglish ($0.505$--$0.598$) and $0.108$ for \dsStudent ($0.549$--$0.657$). Among the free-text data sets, the LLMs agree within $0.019$ on every data set except \dsAdult ($0.617$--$0.670$). A stronger gradient-boosted discriminator from \texttt{mostlyai-qa}, applied to the structured columns only, separates synthetic from training rows far more easily (AUROC $0.677$ to $0.997$), consistent with the whole-row LLM judges. The logistic discriminator therefore captures mainly linear differences and understates distinguishability.

\textit{Distributional similarity.} For each free-text column, we represent every real-training, real-holdout, and synthetic document as a term frequency--inverse document frequency (TF-IDF) vector, which weights each word and word pair by how often it appears in the document and down-weights terms that are common across documents. The vocabulary is fitted on all three sets together, keeps at most $200{,}000$ terms, and excludes terms that appear in fewer than two documents. We then reduce the vectors to at most $768$ dimensions with truncated singular value decomposition (SVD), so that all documents lie in one shared space. In this space, we compute the Fr\'echet distance~\citep{heusel2017fid} and the maximum mean discrepancy (MMD)~\citep{gretton2012mmd} between the real-training and synthetic sets, and between the real-training and real-holdout sets. For both metrics, we report the synthetic distance along with its ratio to the real training-versus-real holdout distance; a ratio close to 1 indicates that the synthetic text is as close to the training distribution as an independent sample from real data. We compute MMD in blocks to limit memory usage and set its scale to the typical distance between documents, estimated from up to $500$ documents in each of the compared sets.
\label{app:distributional-distance}

\textit{Linguistic quality.}
\label{app:linguistic-quality}
For each free-text column, we compare the synthetic text with the real holdout text. We measure mean document length as the whitespace word count. We measure lexical diversity with the moving-average type-token ratio (MATTR)~\citep{covington2010mattr} over windows of $100$ lowercased words, and phrase repetition with Distinct-2~\citep{li2016diversity}, the fraction of distinct word bigrams among all bigrams, where bigrams are formed only within documents. For both measures, we split words with a regular expression rather than whitespace, so that punctuation in list-like fields such as \dsAirbnb amenities does not inflate apparent diversity. Because both measures depend on text length, we compute them on the same number of words for every text set compared for a column: the real text, each generator's synthetic text, and the $k=0$ ablation. This number is the smallest total word count among these sets. Each set is reduced to it by shuffling whole documents and truncating the last one, and results are averaged over five random seeds.

\textit{Semantic similarity.} For each free-text column, we compute BERTScore F1~\citep{zhang2020bertscore} with DistilBERT embeddings between each synthetic text and a real holdout text drawn at random, with replacement, and average over all synthetic texts. We also compute MAUVE~\citep{pillutla2021mauve} between $500$ randomly sampled synthetic texts and $500$ randomly sampled real holdout texts. BERTScore measures how semantically similar synthetic texts are to typical real texts from the same column, whereas MAUVE compares the overall distributions of synthetic and real text. Together, they describe semantic fidelity at the level of individual texts and of the whole column.

\textit{LLM-as-a-judge evaluation.} A judge LLM receives one example at a time and labels it as real or synthetic. We evaluate two settings: a per-column setting, in which the judge receives a single free-text field, and a whole-row setting, in which the judge receives the entire row, including structured attributes and all free-text fields. For each data set, generator, and setting, we draw $128$ real holdout examples and $128$ synthetic examples without replacement and present them in random order. The prompt is zero-shot, asks for a label without explanation, and is decoded with temperature $0$ (\Pro and \Gfl with reasoning enabled; \GPT reasons by default at temperature $1$); responses that cannot be parsed are counted as incorrect. For every judge, we report accuracy, sensitivity, specificity, the number of parsing failures, and whether the judge collapsed to predicting a single class. We evaluate four judge models: \Pro, \Gfl, \GPT, and \Qfourteen (Section~\ref{sec:datasets:generators_and_judges}). Because \citet{zheng2023judging} raise the possibility that LLM judges favor their own outputs, we also analyze the case where the judge evaluates outputs generated by the same underlying model.

\textit{Downstream utility.} For each data set with a designated binary target column, we train a logistic regression classifier~\citep{pedregosa2011sklearn} on the synthetic data and evaluate it on the real holdout set. The classifier uses the default scikit-learn settings, without class weighting, and the same combined structured-and-free-text representation as the joint fidelity discriminator. We report AUROC, accuracy, balanced accuracy, and weighted F1. As a baseline, we repeat the procedure training on the real training set instead. The difference between the two quantifies how much of the predictive relationship between the features and the target is preserved by the synthetic data.

\textit{Identical-match rate and DCR share.} We compute the identical-match rate and DCR share on the structured columns with \texttt{mostlyai-qa}~\citep{sidorenko2025benchmarking}. The library encodes numeric columns with a per-column quantile transform and categorical columns with PCA-reduced embeddings, concatenates and L2-normalizes the result, and computes nearest-neighbor distances over this joint encoding. Because the library does not seed all sampling operations, we repeat each evaluation 3 times and report the median for each data set.

\textit{Distance-based MIA.} Using only the structured columns, we compute for each real row the Euclidean distance to its nearest synthetic row, after standardizing numerical features and converting categorical features to integer codes. Smaller distances indicate stronger similarity to the synthetic data, so we use the negative nearest-neighbor distance as the attack score, labeling real training rows as members and real holdout rows as non-members. We evaluate the attack with AUROC and report the worst-case AUROC, $\max(\mathrm{AUROC},1-\mathrm{AUROC})$, so that $0.5$ represents no leakage regardless of the direction of the signal. Values materially above $0.5$ indicate that distance to the synthetic data helps distinguish training members from non-members. Each set is capped at $20{,}000$ rows.

\textit{Statistical testing protocol.}
\label{app:stat-testing}
All comparisons use two-sided exact binomial sign tests on paired results: each pair compares two configurations on the same data set and judge; ties are excluded, and the number of pairs favoring one configuration is tested against $p=0.5$. Unless otherwise stated, significance is assessed at the $5\%$ level. We apply five such tests. (i) For the judge comparison, we pair the accuracies of two judges across all $51$ evaluations, comprising the $11$ column-level and $6$ whole-row evaluations of each of the three $k=5$ generators, and apply a Bonferroni correction for the six pairwise comparisons among the four judges ($\alpha\approx0.0083$). (ii) For the comparison with no retrieval, we pair whole-row judge accuracy at $k=5$ and $k=0$ for each data set and judge, which we report in Appendix~\ref{app:ablation}. (iii) For the \Qseven comparison, we pair whole-row judge accuracy of NIFTSy and \Qseven for each data set and judge. (iv) For structured fidelity, we pair NIFTSy and \Qseven on each data set. (v) For the free-text quality in the comparison with no retrieval, we pair $k=5$ and $k=0$ on each free-text column, separately for the Fr\'echet ratio, MMD ratio, BERTScore F1, and MAUVE.

For quality control, we flag a judge evaluation as degenerate when at least $95\%$ of its predictions belong to a single class, and record parsing failures when more than $5\%$ of responses cannot be interpreted. Parsing failures occur only for \Pro, when its reasoning exhausts the output-token limit and the request returns no answer; such a failure discards the whole batch of $32$ requests, which are counted as incorrect, so they can only lower \Pro's accuracy. Flagged evaluations are retained in all analyses and reported in Appendix~\ref{app:judge-bias}. Apart from the Bonferroni correction in (i), we do not correct for multiple testing, because each test addresses a distinct question; all $p$-values are reported so that readers can apply an alternative correction.

\section{Experimental Details}

\begin{table}[tbp]
\centering
\footnotesize
\begin{tabular}{lll}
\toprule
\textbf{Data set} & \textbf{Repository ID} & \textbf{Source} \\
\midrule
\dsAdult     & \texttt{adult\_with\_three}    & \citet{adult1996}                  \\
\dsAirbnb    & \texttt{Airbnb}                & \citet{airbnb_kaggle}              \\
\dsComplaint & \texttt{consumer\_complaint}   & \citet{consumercomplaint_kaggle}   \\
\dsJobs      & \texttt{fake\_job\_postings}   & \citet{vidros2017emscad}           \\
\dsKick      & \texttt{Kickstarter}           & \citet{kickstarter_kaggle}         \\
\dsNetflix   & \texttt{netflix\_titles}       & \citet{netflix_kaggle}             \\
\dsEnglish   & \texttt{english\_teaching}     & \citet{englishteaching_archive}    \\
\dsSpotify   & \texttt{Spotify}               & \citet{spotify_kaggle}             \\
\dsStudent   & \texttt{student\_satisfaction} & \citet{studentsatisfaction_kaggle} \\
\bottomrule
\end{tabular}
\caption{\textbf{Data set sources.} The table lists the repository identifier and source reference for each of the nine evaluation data sets. One data set required special handling: \dsAdult augments the {UCI} Adult data set with three {LLM}-generated free-text columns.}
\label{tab:dataset-sources}
\end{table}

\label{app:Datasets1}
\textit{Data sets.} The nine data sets cover housing, finance, education, employment, and media, and vary in schema complexity, size, and mix of structured and free-text columns (Table~\ref{tab:datasets}). \dsAdult extends the UCI Adult data set with three free-text columns generated by Gemini-3-flash-preview. For each row, the model receives nine of its structured attributes, excluding the income label, and writes a short survey-style response consistent with them. The prompts and generation script are in the released repository~\citep{repository}. \dsComplaint comes from the Consumer Financial Protection Bureau's release of about $1.3$ million records; like every data set, it is evaluated on a random sample of $20{,}000$ rows (Section~\ref{sec:eval}). Narratives were published only with consumer consent until the CFPB stopped publishing them in 2026, so only about $30\%$ of rows have a non-empty consumer\_complaint\_narrative, and the free-text metrics for this data set use only these rows.

\dsEnglish was originally hosted on Kaggle and is no longer available there. Its feedback texts repeat a small set of templates, so its responses are template-generated rather than written by real respondents. We use an archived copy, since our evaluation does not require human-written data. This case shows a risk of releasing synthetic data: it can circulate online and be mistaken for real data, so shared synthetic data sets should be clearly labeled as synthetic. \dsKick required light preprocessing: we removed a small number of rows corrupted by unescaped commas in the \texttt{name} field and dropped a few redundant or identifier columns. We likewise drop identifier columns from \dsJobs (\texttt{job\_id}), \dsEnglish (\texttt{Student\_ID}), and \dsSpotify (\texttt{track\_id} and a row index), and the long-text columns \texttt{company\_profile}, \texttt{requirements}, and \texttt{benefits} from \dsJobs, leaving \texttt{description} as its free-text column.

\textit{LLM identifiers.}
\label{app:models}
The exact API or Hugging Face identifiers, beyond the LLM names already given in Table~\ref{tab:generators}, are \texttt{gemini-3.1-flash-lite} (\Gfl), \texttt{gemini-4-argon} (\Pro, judge only), \texttt{Qwen/Qwen2.5-14B-Instruct} (\Qfourteen), \texttt{gpt-6-luna} (\GPT), and \texttt{Qwen/Qwen\-2.5-7B-Instruct} (\Qseven, the GReaT baseline). Hosted models were accessed through their providers' APIs, and local models were loaded from Hugging Face and served with vLLM.

\textit{Judge inference settings.}
\label{app:judges}
We decode with top-$p$ $1$ in addition to temperature $0$, and parse the label by matching ``real'' or ``synthetic'' in the response. For the Gemini judges, \Pro and \Gfl, we use a dynamic thinking budget instead of disabling reasoning, because reasoning tokens count toward the output limit and a fixed budget can run out before a label is produced. \GPT is a reasoning model and is used at its default reasoning setting, which fixes its temperature at $1$, both as a judge and as a generator; only \Qfourteen answers without reasoning. Per-judge output token limits are in the released configuration files~\citep{repository}.

\begin{table}[tbp]
\centering
\footnotesize
\begin{tabular}{lccc}
\toprule
\textbf{Data set} & \textbf{Univariate} & \textbf{Bivariate} & \textbf{Trivariate} \\ \midrule
\dsAdult      & \textbf{0.992} & 0.925 & 0.837 \\
\dsAirbnb     & \textbf{0.992} & 0.899 & 0.792 \\
\dsComplaint  & \textbf{0.985} & 0.895 & 0.780 \\
\dsJobs       & \textbf{0.941} & 0.841 & 0.740 \\
\dsKick       & \textbf{0.988} & 0.927 & 0.839 \\
\dsNetflix    & \textbf{0.852} & 0.656 & 0.503 \\
\dsEnglish    & \textbf{0.975} & 0.896 & 0.738 \\
\dsSpotify    & \textbf{0.957} & 0.891 & 0.808 \\
\dsStudent    & \textbf{0.880} & 0.662 & 0.425 \\
\bottomrule
\end{tabular}
\caption{\textbf{Structured-data fidelity by component.} Univariate, bivariate, and trivariate fidelity averaged across the three LLM generators with $k=5$. Fidelity decreases with interaction order.}
\label{tab:fidelity-components}
\end{table}

\begin{table}[tb]
\centering
\footnotesize
\begin{tabular}{lccc}
\toprule
\textbf{Data set} & \textbf{\Gfl} & \textbf{\GPT} & \textbf{\Qfourteen} \\ \midrule
\dsAdult      & 0.919 & 0.917 & 0.919 \\
\dsAirbnb     & 0.895 & 0.894 & 0.894 \\
\dsComplaint  & 0.887 & 0.888 & 0.886 \\
\dsJobs       & 0.849 & 0.837 & 0.837 \\
\dsKick       & 0.918 & 0.918 & 0.919 \\
\dsNetflix    & 0.670 & 0.671 & 0.671 \\
\dsEnglish    & 0.869 & 0.870 & 0.870 \\
\dsSpotify    & 0.885 & 0.885 & 0.884 \\
\dsStudent    & 0.656 & 0.652 & 0.659 \\
\bottomrule
\end{tabular}
\caption{\textbf{Structured fidelity by generator.} Overall structured fidelity for the three generators with $k=5$. The choice of LLM does not affect structured fidelity.}
\label{tab:fidelity-models}
\end{table}

\section{Additional Results}
\label{app:fidelity}
\textit{Structured fidelity.} Table~\ref{tab:fidelity-components} reports the full breakdown of univariate, bivariate, and trivariate fidelity averaged across the three LLM generators with $k=5$. Univariate fidelity is consistently highest across all data sets, while bivariate and trivariate fidelity decrease as higher-order relationships are evaluated. Table~\ref{tab:fidelity-models} reports overall structured fidelity for each LLM generator with $k=5$. NPGC generates the structured columns without the LLM, so the differences between generators, all at most $0.012$, reflect only run-to-run sampling variation.

\begin{table}[tbp]
\centering
\footnotesize
\resizebox{\textwidth}{!}{%
\begin{tabular}{lccc ccc ccc}
& \multicolumn{3}{c}{Words} & \multicolumn{3}{c}{MATTR} & \multicolumn{3}{c}{Distinct-2} \\
\cmidrule(lr){2-4}\cmidrule(lr){5-7}\cmidrule(lr){8-10}
\textbf{Data set (column)} & \Gfl & \GPT & \Qfourteen & \Gfl & \GPT & \Qfourteen & \Gfl & \GPT & \Qfourteen \\ \midrule
\dsAdult (job\_description)      & 72.8 & \textbf{66.9} & 50.9 & 0.787 & 0.748 & 0.828 & 0.138 & 0.113 & 0.230 \\
\dsAdult (daily\_tasks)          & 29.1 & \textbf{28.5} & 20.9 & 0.808 & 0.779 & 0.863 & 0.264 & 0.227 & 0.366 \\
\dsAdult (work\_snippet)         & \textbf{9.0} & 9.5 & 10.0 & 0.699 & 0.711 & 0.850 & 0.269 & 0.275 & 0.501 \\
\dsAirbnb (name)                 & 6.6 & \textbf{6.1} & 5.4 & 0.620 & 0.500 & 0.625 & 0.258 & 0.161 & 0.312 \\
\dsAirbnb (amenities)            & 45.7 & 31.1 & \textbf{36.9} & 0.664 & 0.588 & 0.577 & 0.063 & 0.048 & 0.038 \\
\dsComplaint (narrative)         & 86.3 & 48.8 & \textbf{87.0} & 0.735 & 0.652 & 0.839 & 0.160 & 0.082 & 0.306 \\
\dsJobs (description)            & 228.2 & 129.5 & \textbf{151.4} & 0.777 & 0.770 & 0.841 & 0.190 & 0.156 & 0.226 \\
\dsKick (name)                   & 6.2 & \textbf{5.9} & 4.5 & 0.797 & 0.715 & 0.841 & 0.469 & 0.381 & 0.667 \\
\dsNetflix (title)               & 3.1 & \textbf{3.1} & 2.8 & 0.727 & 0.679 & 0.809 & 0.568 & 0.532 & 0.745 \\
\dsNetflix (cast)                & 21.0 & 13.3 & \textbf{16.1} & 0.956 & 0.846 & 0.970 & 0.722 & 0.636 & 0.812 \\
\dsNetflix (description)         & 25.4 & \textbf{23.5} & 21.2 & 0.803 & 0.789 & 0.809 & 0.479 & 0.495 & 0.498 \\
\bottomrule
\end{tabular}%
}
\caption{\textbf{Free-text linguistic quality by generator.} Synthetic values for \Gfl, \GPT, and \Qfourteen; real reference values are in Table~\ref{tab:linguistic-quality}. \Qfourteen produces shorter text with higher lexical diversity in most columns.}
\label{tab:linguistic-quality-bygen}
\end{table}

\begin{table}[tbp]
\centering
\footnotesize
\begin{tabular}{lcccc}
\toprule
\textbf{Data set (column)} & \textbf{\Gfl} & \textbf{\Pro} & \textbf{\GPT} & \textbf{\Qfourteen} \\ \midrule
\dsAdult (job\_description)
    & \textbf{50.4 $\pm$ 14.6} & 50.0 $\pm$ 0.0 & 50.0 $\pm$ 0.0 & 50.1 $\pm$ 0.9 \\
\dsAdult (daily\_tasks)
    & 32.9 $\pm$ 10.5 & \textbf{50.0 $\pm$ 0.4} & 48.6 $\pm$ 2.5 & 36.6 $\pm$ 3.8 \\
\dsAdult (work\_snippet)
    & \textbf{51.7 $\pm$ 6.8} & 50.8 $\pm$ 0.8 & 49.2 $\pm$ 1.2 & 50.0 $\pm$ 0.7 \\
\dsAirbnb (name)
    & 52.0 $\pm$ 1.7 & \textbf{83.5 $\pm$ 5.3} & 70.4 $\pm$ 2.2 & 51.6 $\pm$ 0.7 \\
\dsAirbnb (amenities)
    & 56.1 $\pm$ 9.6 & \textbf{82.3 $\pm$ 24.6} & 74.1 $\pm$ 16.8 & 46.7 $\pm$ 4.2 \\
\dsComplaint (narrative)
    & 75.1 $\pm$ 11.1 & 85.5 $\pm$ 11.2 & \textbf{87.4 $\pm$ 5.6} & 60.4 $\pm$ 9.0 \\
\dsJobs (description)
    & 78.1 $\pm$ 13.8 & \textbf{100.0 $\pm$ 0.0} & 97.7 $\pm$ 0.4 & 35.7 $\pm$ 2.6 \\
\dsKick (name)
    & 57.4 $\pm$ 5.9 & \textbf{86.1 $\pm$ 2.3} & 66.9 $\pm$ 1.2 & 50.5 $\pm$ 0.5 \\
\dsNetflix (title)
    & 67.4 $\pm$ 8.1 & \textbf{85.0 $\pm$ 2.0} & 76.2 $\pm$ 9.8 & 49.5 $\pm$ 7.3 \\
\dsNetflix (cast)
    & 72.5 $\pm$ 8.0 & \textbf{81.1 $\pm$ 9.2} & 76.0 $\pm$ 8.0 & 54.0 $\pm$ 8.0 \\
\dsNetflix (description)
    & 83.2 $\pm$ 10.5 & \textbf{94.9 $\pm$ 1.0} & 61.3 $\pm$ 1.2 & 44.9 $\pm$ 4.3 \\
\bottomrule
\end{tabular}
\caption{\textbf{Column-level LLM judge accuracy.} Values are percentages. Each cell reports the mean $\pm$ standard deviation across \Gfl, \GPT, and \Qfourteen generation. Values closer to $50$ indicate greater difficulty distinguishing real from synthetic text. \Pro is the most accurate judge for most columns.}
\label{tab:judge-accuracy}
\end{table}

\textit{Linguistic quality.}
\label{app:linguistic-quality-results}
Table~\ref{tab:linguistic-quality-bygen} reports the per-generator values behind the averages in Table~\ref{tab:linguistic-quality}. All three generators match real word count closely in most columns, and \Qfourteen writes shorter text than real in $9$ of $11$ columns. No generator matches the length of \dsComplaint narratives: all three write less than half of the real mean of $193.7$ words ($48.8$ to $87.0$). The other large deviations are on \dsJobs descriptions, where \Gfl writes $228.2$ and \GPT $129.5$ words against a real mean of $166.3$. \Gfl and \GPT are more repetitive than real text (lower Distinct-2) in every column except \dsAirbnb amenities. \Qfourteen is less repetitive than real text in the three \dsAdult columns and \dsAirbnb amenities, but Distinct-2 counts bigrams only within each entry, and shorter entries naturally contain fewer repeated bigrams, so part of this advantage likely comes from its shorter outputs. MATTR shows no consistent direction for any generator: each is above the real value in some columns and below it in others.

\begin{table}[tpb]
\centering
\footnotesize
\resizebox{\textwidth}{!}{%
\begin{tabular}{lcccc cccc cccc}
 & \multicolumn{4}{c}{\Gfl generator} & \multicolumn{4}{c}{\GPT generator} & \multicolumn{4}{c}{\Qfourteen generator} \\
\cmidrule(lr){2-5}\cmidrule(lr){6-9}\cmidrule(lr){10-13}
\textbf{Data set (column)} & \Gfl & \Pro & \GPT & \Qfourteen & \Gfl & \Pro & \GPT & \Qfourteen & \Gfl & \Pro & \GPT & \Qfourteen \\ \midrule
\dsAdult (job\_description)  & \textbf{66.0} & 50.0 & 50.0 & 49.6 & 37.1 & \textbf{50.0} & \textbf{50.0} & 49.6 & 48.0 & 50.0 & 50.0 & \textbf{51.2} \\
\dsAdult (daily\_tasks)      & 41.0 & \textbf{50.4} & 50.0 & 35.9 & 36.7 & \textbf{50.0} & \textbf{50.0} & 40.6 & 21.1 & \textbf{49.6} & 45.7 & 33.2 \\
\dsAdult (work\_snippet)     & 49.2 & \textbf{50.8} & 49.2 & 49.6 & 46.5 & \textbf{51.6} & 50.4 & 49.6 & \textbf{59.4} & 50.0 & 48.0 & 50.8 \\
\dsAirbnb (name)             & 50.0 & \textbf{82.8} & 70.3 & 51.2 & 52.7 & \textbf{78.5} & 68.4 & 52.3 & 53.1 & \textbf{89.1} & 72.7 & 51.2 \\
\dsAirbnb (amenities)        & 67.2 & \textbf{96.1} & 84.4 & 44.9 & 50.8 & \textbf{96.9} & 83.2 & 43.8 & 50.4 & 53.9 & \textbf{54.7} & 51.6 \\
\dsComplaint (narrative)     & \textbf{87.9} & 78.1 & 85.2 & 68.0 & 69.1 & 80.1 & \textbf{83.2} & 62.9 & 68.4 & \textbf{98.4} & 93.8 & 50.4 \\
\dsJobs (description)        & 73.0 & \textbf{100.0} & 98.0 & 34.0 & 67.6 & \textbf{100.0} & 97.7 & 34.4 & 93.8 & \textbf{100.0} & 97.3 & 38.7 \\
\dsKick (name)               & 57.4 & \textbf{88.7} & 68.0 & 50.8 & 51.6 & \textbf{85.2} & 65.6 & 50.0 & 63.3 & \textbf{84.4} & 67.2 & 50.8 \\
\dsNetflix (title)           & 70.7 & \textbf{86.7} & 81.6 & 50.4 & 58.2 & \textbf{82.8} & 64.8 & 41.8 & 73.4 & \textbf{85.5} & 82.0 & 56.2 \\
\dsNetflix (cast)            & 69.5 & \textbf{78.1} & 76.2 & 47.3 & 81.6 & \textbf{91.4} & 84.0 & 62.9 & 66.4 & \textbf{73.8} & 68.0 & 52.0 \\
\dsNetflix (description)     & 88.3 & \textbf{95.3} & 61.3 & 49.2 & 71.1 & \textbf{93.8} & 60.2 & 40.6 & 90.2 & \textbf{95.7} & 62.5 & 44.9 \\
\bottomrule
\end{tabular}%
}
\caption{\textbf{Column-level LLM judge accuracy by generator.} Values are percentages. Each group of four columns reports the accuracy of the four judges on free text from the named generator with $k=5$. Values closer to $50$ indicate greater difficulty distinguishing real from synthetic text. \Pro is the most accurate judge for most columns with every generator, while \Qfourteen stays close to chance.}
\label{tab:judge-bygen}
\end{table}

\begin{table}[tbp]
\centering
\footnotesize
\begin{tabular}{lcccc}
\toprule
\textbf{Data set} & \textbf{\Gfl} & \textbf{\Pro} & \textbf{\GPT} & \textbf{\Qfourteen} \\ \midrule
\dsAdult
    & 50.0 $\pm$ 0.0 & \textbf{88.4 $\pm$ 5.2} & 52.2 $\pm$ 0.2 & 48.3 $\pm$ 5.3 \\
\dsAirbnb
    & 84.1 $\pm$ 1.8 & \textbf{99.5 $\pm$ 0.5} & 89.2 $\pm$ 2.6 & 41.1 $\pm$ 1.5 \\
\dsComplaint
    & 68.0 $\pm$ 7.4 & \textbf{98.8 $\pm$ 0.0} & 95.4 $\pm$ 1.6 & 55.2 $\pm$ 1.5 \\
\dsJobs
    & 68.1 $\pm$ 10.6 & \textbf{99.1 $\pm$ 0.2} & 97.5 $\pm$ 0.2 & 60.3 $\pm$ 4.0 \\
\dsKick
    & 77.0 $\pm$ 6.7 & \textbf{95.3 $\pm$ 1.2} & 88.0 $\pm$ 5.5 & 61.2 $\pm$ 2.5 \\
\dsNetflix
    & 97.8 $\pm$ 1.5 & \textbf{99.6 $\pm$ 0.4} & 95.1 $\pm$ 0.8 & 79.6 $\pm$ 4.3 \\
\bottomrule
\end{tabular}
\caption{\textbf{Whole-row LLM judge accuracy.} Values are percentages. Each cell reports the mean $\pm$ standard deviation across \Gfl, \GPT, and \Qfourteen generation. Values closer to $50$ indicate greater difficulty distinguishing real from synthetic rows. \Pro is the most accurate judge on every data set.}
\label{tab:judge-wholerow}
\end{table}

\textit{LLM judge accuracy.}
\label{app:judge-results}
\label{app:judge-wholerow}
Table~\ref{tab:judge-bygen} reports column-level judge accuracy for each $k=5$ NIFTSy generator, and Table~\ref{tab:judge-accuracy} averages these values across generators. Accuracy depends mainly on the judge rather than on the generator: averaged over columns, \Pro is the most accurate judge for every generator ($75.5\%$--$78.2\%$), followed by \GPT ($67.4\%$--$70.4\%$) and \Gfl ($56.6\%$--$65.5\%$), while \Qfourteen stays near chance ($48.0\%$--$48.3\%$). Some judges fall well below chance, systematically mislabeling real and synthetic text: \Qfourteen on \dsJobs descriptions for every generator ($34.0\%$--$38.7\%$), and \Gfl on \Qfourteen-generated \dsAdult daily tasks ($21.1\%$). The largest differences between judges occur for \dsJobs and \dsNetflix descriptions, where \Pro exceeds \Qfourteen by $64.3$ and $50.0$ percentage points on average. Judges are not consistently less accurate on their own text: \Gfl is more accurate on its own text ($65.5\%$) than on text from the other two generators, the accuracy of \GPT on its own text lies between its accuracy on the other two, and \Qfourteen is near chance for all three. For whole rows (Table~\ref{tab:judge-wholerow-bygen}; mean and standard deviation in Table~\ref{tab:judge-wholerow}), \Pro exceeds $95\%$ for every generator ($95.6\%$--$97.5\%$), while \Gfl and \GPT label all or nearly all \dsAdult rows as synthetic for every generator (Appendix~\ref{app:judge-bias}).

\begin{table}[tbp]
\centering
\footnotesize
\resizebox{\textwidth}{!}{%
\begin{tabular}{lcccc cccc cccc}
 & \multicolumn{4}{c}{\Gfl generator} & \multicolumn{4}{c}{\GPT generator} & \multicolumn{4}{c}{\Qfourteen generator} \\
\cmidrule(lr){2-5}\cmidrule(lr){6-9}\cmidrule(lr){10-13}
\textbf{Data set} & \Gfl & \Pro & \GPT & \Qfourteen & \Gfl & \Pro & \GPT & \Qfourteen & \Gfl & \Pro & \GPT & \Qfourteen \\ \midrule
\dsAdult                     & 50.0 & \textbf{91.4} & 52.0 & 48.4 & 50.0 & \textbf{82.4} & 52.3 & 43.0 & 50.0 & \textbf{91.4} & 52.3 & 53.5 \\
\dsAirbnb                    & 85.5 & \textbf{99.2} & 89.8 & 41.8 & 84.8 & \textbf{99.2} & 91.4 & 39.5 & 82.0 & \textbf{100.0} & 86.3 & 42.2 \\
\dsComplaint                 & 66.0 & \textbf{98.8} & 94.9 & 56.2 & 61.7 & \textbf{98.8} & 94.1 & 55.9 & 76.2 & \textbf{98.8} & 97.3 & 53.5 \\
\dsJobs                      & 69.1 & \textbf{99.2} & 97.7 & 57.4 & 57.0 & \textbf{98.8} & 97.3 & 58.6 & 78.1 & \textbf{99.2} & 97.7 & 64.8 \\
\dsKick                      & 76.2 & \textbf{96.5} & 93.0 & 58.6 & 70.7 & \textbf{95.3} & 82.0 & 61.3 & 84.0 & \textbf{94.1} & 89.1 & 63.7 \\
\dsNetflix                   & 98.4 & \textbf{100.0} & 94.1 & 81.6 & 96.1 & \textbf{99.2} & 95.3 & 74.6 & 98.8 & \textbf{99.6} & 95.7 & 82.4 \\
\bottomrule
\end{tabular}%
}
\caption{\textbf{Whole-row LLM judge accuracy by generator.} Values are percentages. Each group of four columns reports the accuracy of the four judges on complete rows from the named generator with $k=5$. Values closer to $50$ indicate greater difficulty distinguishing real from synthetic rows. \Pro is the most accurate judge on every data set for every generator, with at least $94.1\%$ outside \dsAdult. \dsNetflix rows are the easiest to detect, with \Gfl and \Pro above $96\%$ for every generator.}
\label{tab:judge-wholerow-bygen}
\end{table}

Table~\ref{tab:judge-pairwise} reports the pairwise sign tests behind the judge ranking in Section~\ref{sec:results:freetext}, computed over the $51$ evaluations of Tables~\ref{tab:judge-bygen} and~\ref{tab:judge-wholerow-bygen}.

\begin{table}[tbp]
\centering
\footnotesize
\begin{tabular}{llcccc}
\toprule
\textbf{Judge A} & \textbf{Judge B} & \textbf{A more accurate} & \textbf{B more accurate} & \textbf{Ties} & \textbf{$p$} \\ \midrule
\Gfl & \Pro & 3 & \textbf{48} & 0 & $2.0\times10^{-11}$ \\
\Gfl & \GPT & 9 & \textbf{41} & 1 & $5.6\times10^{-6}$ \\
\Gfl & \Qfourteen & \textbf{41} & 10 & 0 & $1.5\times10^{-5}$ \\
\Pro & \GPT & \textbf{44} & 3 & 4 & $2.5\times10^{-10}$ \\
\Pro & \Qfourteen & \textbf{49} & 2 & 0 & $1.2\times10^{-12}$ \\
\GPT & \Qfourteen & \textbf{47} & 4 & 0 & $2.4\times10^{-10}$ \\
\bottomrule
\end{tabular}
\caption{\textbf{Pairwise judge comparison.} Each row pairs the accuracies of two judges over the same $51$ evaluations: the column-level and whole-row evaluations of the three $k=5$ NIFTSy generators (Tables~\ref{tab:judge-bygen} and~\ref{tab:judge-wholerow-bygen}). Counts give the evaluations in which each judge is more accurate; the larger count is in bold. $p$ is the two-sided exact binomial sign test over non-tied evaluations. All six comparisons are significant after a Bonferroni correction ($\alpha\approx0.0083$).}
\label{tab:judge-pairwise}
\end{table}

\textit{Self-judge bias.}
\label{app:judge-bias}
\Gfl, \GPT, and \Qfourteen act as both generators and judges, so a judge might be less accurate on rows from its own model. For each of these three judges and each of the six data sets in Table~\ref{tab:judge-wholerow-bygen}, we compare the judge's whole-row accuracy on its own rows with its mean accuracy on the other two generators' rows, giving $18$ comparisons. One is a tie (\Gfl on \dsAdult, where it labels every row synthetic). In the remaining $17$, self-judge accuracy is higher in $11$: $3$ of $5$ for \Gfl, $3$ of $6$ for \GPT, and $5$ of $6$ for \Qfourteen (two-sided sign test, $p=0.33$). We therefore find no consistent self-judge bias. Comparing a self-judge against the other judges instead mostly reflects judge strength, since the judge ranking is the same for every generator (Appendix~\ref{app:judge-results}).

An evaluation is single-class when the judge assigns the same label to all examples, yielding $50\%$ accuracy on our balanced samples. Of the $72$ whole-row evaluations at $k=5$ (six data sets, three generators, four judges), three are single-class: \Gfl on \dsAdult for all three generators, and \GPT is nearly so, labeling $97.7\%$--$98.0\%$ of \dsAdult rows synthetic. Across all $144$ whole-row evaluations, including the comparison with no retrieval and the \Qseven comparison, three more occur: \Gfl on \dsAdult at $k=0$ and for \Qseven, and \GPT on \dsEnglish for \Qseven. Single-class evaluations are therefore concentrated on \dsAdult rather than on self-judging. Under the quality-control criteria of Appendix~\ref{app:stat-testing}, $47$ of all judge evaluations are degenerate ($33$ on \dsAdult) and $5$, all by \Pro, have parsing failures above $5\%$. We retain all of them in all analyses.

\begin{table}[tbp]
\centering
\footnotesize
\resizebox{\textwidth}{!}{%
\begin{tabular}{lcccc cccc cccc}
 & \multicolumn{4}{c}{\Gfl} & \multicolumn{4}{c}{\GPT} & \multicolumn{4}{c}{\Qfourteen} \\
\cmidrule(lr){2-5}\cmidrule(lr){6-9}\cmidrule(lr){10-13}
\textbf{Data set} & AUC & Acc. & Bal.\ acc. & F1 & AUC & Acc. & Bal.\ acc. & F1 & AUC & Acc. & Bal.\ acc. & F1 \\ \midrule
\dsAdult          & 0.83 & 0.78 & 0.55 & 0.71 & 0.83 & 0.77 & 0.54 & 0.70 & 0.83 & 0.77 & 0.54 & 0.70 \\
\dsAirbnb$^\dagger$ & 0.74 & 0.81 & 0.50 & 0.72 & 0.74 & 0.81 & 0.50 & 0.72 & 0.75 & 0.81 & 0.50 & 0.72 \\
\dsJobs$^\dagger$ & 0.75 & 0.95 & 0.50 & 0.92 & 0.77 & 0.95 & 0.50 & 0.92 & 0.79 & 0.95 & 0.50 & 0.92 \\
\dsNetflix        & 0.88 & 0.82 & 0.73 & 0.80 & 0.88 & 0.81 & 0.73 & 0.80 & 0.88 & 0.82 & 0.74 & 0.80 \\
\bottomrule
\end{tabular}%
}
\tablenote{Balanced accuracy of $0.50$ reflects a majority-class-only classifier with no class weighting (superhost for \dsAirbnb; fraudulent, under $4.8\%$ class prevalence, for \dsJobs).}
\caption{\textbf{Downstream utility (TSTR) by generator.} Each group of four columns reports a classifier trained on the named generator's synthetic data and evaluated on the real holdout set. Results are nearly identical across generators because the classifier relies mainly on the structured columns.}
\label{tab:tstr-full}
\end{table}

\textit{Downstream utility.}
\label{app:tstr}
Table~\ref{tab:tstr-full} reports TSTR results for each $k=5$ NIFTSy generator, and Table~\ref{tab:tstr} reports the mean and standard deviation across generators together with the real-trained baseline. The prediction targets are income for \dsAdult, host\_is\_superhost for \dsAirbnb, fraudulent for \dsJobs, and type for \dsNetflix. The classifier uses the same features as the joint discriminator, with weight $1.0$ for the structured columns and $0.01$ for each text column, so it relies almost entirely on the structured columns that NPGC generates without the LLM. As a result, AUROC differs across generators by at most $0.037$ on \dsJobs and at most $0.004$ on the other data sets. For reference, the real-trained classifier reaches an accuracy/F1 of $0.822/0.811$ on \dsAdult, $0.820/0.766$ on \dsAirbnb, $0.949/0.925$ on \dsJobs, and $0.839/0.837$ on \dsNetflix.

\textit{Retrieval versus no retrieval.}
\label{app:ablation}
Table~\ref{tab:k0-text-app} reports the Fr\'echet ratio and MAUVE for the comparison with no retrieval, and Table~\ref{tab:k0-ablation-full} the whole-row judge accuracy; the setup is described in Section~\ref{sec:results:ablation}. The Fr\'echet ratio favors retrieval in $7$ of $11$ columns ($p=0.55$) and MAUVE in $8$ of $11$ ($p=0.23$). Without retrieval, MAUVE is at most $0.012$ for every column; the three columns where retrieval does not raise it are at this floor in both configurations. For the judges, excluding the $3$ ties, $10$ of $21$ pairs favor $k=5$ ($p=1.00$). No judge consistently favors either configuration: \Gfl favors $k=5$ in $4$ of its $5$ non-tied pairs, \GPT in $3$ of $5$, \Qfourteen in $2$ of $6$, and \Pro in $1$ of $5$. All differences for \GPT and all but one for \Pro are below $5$ percentage points, because both judges detect most synthetic rows in both configurations. The largest differences are on \dsAdult, for \Qfourteen ($48.4\%$ at $k=5$, $73.8\%$ at $k=0$) and \Pro ($91.4\%$ and $71.5\%$). \Pro's $k=0$ value is lowered by $64$ unanswered requests counted as incorrect (Appendix~\ref{app:stat-testing}); on the answered requests its accuracy is $95.3\%$, which would reverse this pair without changing the test result. The \Gfl tie on \dsAdult is a single-class evaluation in both configurations (Appendix~\ref{app:judge-bias}).

\begin{table}[tbp]
\centering
\footnotesize
\begin{tabular}{lcc cc}
 & \multicolumn{2}{c}{Fr\'echet ratio} & \multicolumn{2}{c}{MAUVE} \\
\cmidrule(lr){2-3}\cmidrule(lr){4-5}
\textbf{Column} & $k=5$ & $k=0$ & $k=5$ & $k=0$ \\ \midrule
\dsAdult (job\_description)      & \textbf{11.0} & 30.6 & \textbf{0.115} & 0.005 \\
\dsAdult (daily\_tasks)          & \textbf{15.3} & 19.8 & \textbf{0.005} & 0.004 \\
\dsAdult (work\_snippet)         & \textbf{18.4} & 19.4 & \textbf{0.067} & 0.004 \\
\dsAirbnb (name)                 & \textbf{18.1} & 29.0 & \textbf{0.222} & 0.007 \\
\dsAirbnb (amenities)            & \textbf{31.6} & 65.3 & 0.004 & 0.004 \\
\dsComplaint (narrative)         & 21.7 & \textbf{16.5} & 0.006 & \textbf{0.012} \\
\dsJobs (description)            & \textbf{10.9} & 13.2 & 0.007 & 0.007 \\
\dsKick (name)                   & 19.2 & \textbf{17.2} & \textbf{0.316} & 0.009 \\
\dsNetflix (title)               & 6.1 & \textbf{4.0} & \textbf{0.355} & 0.004 \\
\dsNetflix (cast)                & \textbf{3.8} & 11.2 & \textbf{0.771} & 0.004 \\
\dsNetflix (description)         & 7.1 & \textbf{7.0} & \textbf{0.107} & 0.005 \\
\bottomrule
\end{tabular}
\caption{\textbf{Retrieval versus no retrieval: Fr\'echet ratio and MAUVE.} \Gfl with ($k=5$) and without ($k=0$) retrieval, per free-text column, as in Table~\ref{tab:full-quality}; the better configuration is in bold. Neither metric differs significantly between the configurations.}
\label{tab:k0-text-app}
\end{table}

\begin{table}[tbp]
\centering
\footnotesize
\begin{tabular}{lcc cc cc cc}
 & \multicolumn{2}{c}{\Gfl} & \multicolumn{2}{c}{\Pro} & \multicolumn{2}{c}{\GPT} & \multicolumn{2}{c}{\Qfourteen} \\
\cmidrule(lr){2-3}\cmidrule(lr){4-5}\cmidrule(lr){6-7}\cmidrule(lr){8-9}
\textbf{Data set} & $k=5$ & $k=0$ & $k=5$ & $k=0$ & $k=5$ & $k=0$ & $k=5$ & $k=0$ \\ \midrule
\dsAdult     & \textbf{50.0} & \textbf{50.0} & 91.4 & \textbf{71.5} & 52.0 & \textbf{51.6} & \textbf{48.4} & 73.8 \\
\dsAirbnb    & \textbf{85.5} & 89.5 & \textbf{99.2} & \textbf{99.2} & \textbf{89.8} & 93.4 & 41.8 & \textbf{37.5} \\
\dsComplaint & \textbf{66.0} & 83.6 & 98.8 & \textbf{98.4} & \textbf{94.9} & 99.2 & \textbf{56.2} & 56.6 \\
\dsJobs      & 69.1 & \textbf{62.1} & \textbf{99.2} & 99.6 & \textbf{97.7} & \textbf{97.7} & 57.4 & \textbf{52.3} \\
\dsKick      & \textbf{76.2} & 91.4 & 96.5 & \textbf{95.7} & 93.0 & \textbf{91.4} & 58.6 & \textbf{55.5} \\
\dsNetflix   & \textbf{98.4} & 98.8 & 100.0 & \textbf{99.6} & \textbf{94.1} & 95.3 & 81.6 & \textbf{78.5} \\
\bottomrule
\end{tabular}
\caption{\textbf{Retrieval versus no retrieval: whole-row judge accuracy.} Values are percentages. Whole-row judge accuracy for \Gfl with ($k=5$) and without ($k=0$) retrieval; lower is better. Excluding the $3$ ties, $10$ of $21$ pairs favor $k=5$ (two-sided exact binomial sign test, $p=1.00$). No judge consistently favors either configuration.}
\label{tab:k0-ablation-full}
\end{table}

\textit{Retrieval versus random selection.}
The length instruction of each column is the interquartile range of the non-missing training word counts, capped at the column's maximum word budget. Random examples are drawn with a fixed seed from the training rows with non-missing text, the same rows from which examples are retrieved. Mean word counts with random and retrieved examples differ by at most $0.5$ words per column. Because NPGC and retrieval use only the training split, the values in Table~\ref{tab:retrieval-controls} are not directly comparable with Table~\ref{tab:k0-text}. For text--attribute consistency, each structured attribute with $2$ to $20$ categories, and each other numerical attribute binned into training quartiles, is predicted from the text by a logistic regression on TF-IDF features~\citep{pedregosa2011sklearn}, as for TSTR, because it is simple, trained only on real data, and independent of the evaluated LLMs. The score is the mean over attributes, and an attribute is used only if real holdout text exceeds its shuffled control by at least $0.02$, which leaves $3$ to $19$ attributes per column; real holdout text scores $0.05$ to $0.32$. The intervals use $200$ bootstrap resamples of the synthetic rows for MMD and $1{,}000$ for consistency. BERTScore F1 differs by at most $0.003$ between random and retrieved examples, and MAUVE is higher with retrieved examples in $6$ of $11$ columns. TSTR is identical across the variants, because its classifier relies almost entirely on the structured columns. End-to-end generation with retrieved examples took within $3$ seconds of random examples on five data sets and $29\%$ longer on \dsAdult, whose three text columns each require a blended search.

\textit{GReaT-style baseline.}
\label{app:great_ablation} We fine-tune \QsevenFull separately on the row-serialized training data of each data set, following GReaT~\citep{borisov2023language}. All runs use a batch size of $16$ and a maximum sequence length of $256$ tokens, so that training fits in the memory of a single GPU; longer rows, including most \dsComplaint narratives, are truncated. Unlike the original GReaT, we also do not permute the column order, the training loss includes padding tokens, and generated rows that cannot be parsed are kept with missing values. The number of epochs follows a fixed schedule based on training-set size: $20$ epochs for at most $2{,}000$ rows, $15$ for at most $5{,}000$, and $10$ otherwise. 

To keep training time feasible, we cap training data at $20{,}000$ rows for \dsAirbnb, \dsKick, and \dsComplaint, and at $5{,}000$ rows for \dsAdult, \dsJobs, \dsNetflix, and \dsSpotify, so \Qseven sees only part of the training data for these seven data sets. Settings for each data set are in the released configuration files~\citep{repository}.

On \dsKick, \Qseven reaches an overall structured fidelity of only $0.081$. Serialized \dsKick rows contain only about $70$--$90$ tokens, so most of each $256$-token training window is padding. This may make it harder for the $7$B model to learn the schema and row distribution, but we did not test this explanation directly.

Table~\ref{tab:q7g-vs-niftsy-judges-app} reports the per-judge results behind Table~\ref{tab:q7g-vs-niftsy-judges-avg}; the setup is described in Section~\ref{sec:results:finetune}. Excluding the $5$ ties, $19$ of $31$ pairs favor NIFTSy (two-sided exact binomial sign test, $p=0.28$). The $12$ pairs favoring \Qseven are spread over six data sets; \dsAirbnb and \dsJobs account for $3$ each. In contrast, every judge detects \Qseven rows on \dsComplaint and \dsKick with at least $94.9\%$ accuracy.

\begin{table}[tbp]
\centering
\footnotesize
\begin{tabular}{lcc cc cc cc}
 & \multicolumn{2}{c}{\Gfl} & \multicolumn{2}{c}{\Pro} & \multicolumn{2}{c}{\GPT} & \multicolumn{2}{c}{\Qfourteen} \\
\cmidrule(lr){2-3}\cmidrule(lr){4-5}\cmidrule(lr){6-7}\cmidrule(lr){8-9}
\textbf{Data set} & NIFTSy & \Qseven & NIFTSy & \Qseven & NIFTSy & \Qseven & NIFTSy & \Qseven \\ \midrule
\dsAdult     & \textbf{50.0} & \textbf{50.0} & 91.4 & \textbf{72.3} & \textbf{52.0} & 53.1 & 48.4 & \textbf{42.2} \\
\dsAirbnb    & 85.5 & \textbf{84.8} & 99.2 & \textbf{97.7} & 89.8 & \textbf{89.5} & \textbf{41.8} & 72.7 \\
\dsComplaint & \textbf{66.0} & 100.0 & \textbf{98.8} & \textbf{98.8} & \textbf{94.9} & 100.0 & \textbf{56.2} & 99.2 \\
\dsJobs      & 69.1 & \textbf{66.8} & 99.2 & \textbf{97.7} & 97.7 & \textbf{73.4} & \textbf{57.4} & 61.7 \\
\dsKick      & \textbf{76.2} & 97.7 & \textbf{96.5} & 97.7 & \textbf{93.0} & 94.9 & \textbf{58.6} & 98.0 \\
\dsNetflix   & \textbf{98.4} & 98.8 & 100.0 & \textbf{98.8} & \textbf{94.1} & 95.7 & \textbf{81.6} & 92.6 \\
\dsEnglish   & \textbf{50.4} & \textbf{50.4} & 99.6 & \textbf{98.0} & 51.2 & \textbf{50.0} & \textbf{57.0} & 87.1 \\
\dsSpotify   & \textbf{95.3} & \textbf{95.3} & \textbf{99.2} & 99.6 & \textbf{91.4} & 92.6 & 72.7 & \textbf{68.8} \\
\dsStudent   & \textbf{96.7} & 99.6 & \textbf{100.0} & \textbf{100.0} & \textbf{95.1} & 98.0 & \textbf{76.6} & 90.6 \\
\bottomrule
\end{tabular}
\caption{\textbf{Whole-row comparison with \Qseven.} Values are percentages. Whole-row judge accuracy for NIFTSy \Gfl ($k=5$) and \Qseven; lower is better. Excluding the $5$ ties, $19$ of $31$ pairs favor NIFTSy (two-sided exact binomial sign test, $p=0.28$). Judges detect \Qseven rows almost perfectly on \dsComplaint and \dsKick.}
\label{tab:q7g-vs-niftsy-judges-app}
\end{table}

\begin{table}[tbp]
\centering
\footnotesize
\resizebox{\textwidth}{!}{%
\begin{tabular}{lccc ccc ccc}
 & \multicolumn{3}{c}{DCR share} & \multicolumn{3}{c}{MIA, all columns} & \multicolumn{3}{c}{MIA, without labels} \\
\cmidrule(lr){2-4}\cmidrule(lr){5-7}\cmidrule(lr){8-10}
\textbf{Data set} & Run 1 & Run 2 & Run 3 & Run 1 & Run 2 & Run 3 & Run 1 & Run 2 & Run 3 \\ \midrule
\dsAdult      & 0.514 & 0.507 & 0.508 & 0.505 & 0.505 & 0.508 & -- & -- & -- \\
\dsAirbnb     & 0.584 & 0.579 & 0.603 & 0.509 & 0.508 & 0.509 & -- & -- & -- \\
\dsComplaint  & 0.518 & 0.530 & 0.522 & 0.506 & 0.507 & 0.510 & 0.500 & 0.501 & 0.507 \\
\dsJobs       & 0.521 & 0.538 & 0.525 & 0.759 & 0.756 & 0.759 & 0.502 & 0.501 & 0.501 \\
\dsKick       & 0.518 & 0.509 & 0.525 & 0.500 & 0.502 & 0.505 & -- & -- & -- \\
\dsNetflix    & 0.508 & 0.535 & 0.513 & 0.680 & 0.681 & 0.688 & 0.505 & 0.503 & 0.502 \\
\dsEnglish    & 0.497 & 0.485 & 0.503 & 0.506 & 0.504 & 0.509 & -- & -- & -- \\
\dsSpotify    & 0.553 & 0.544 & 0.529 & 0.918 & 0.910 & 0.911 & 0.510 & 0.511 & 0.509 \\
\dsStudent    & 0.612 & 0.603 & 0.578 & 0.533 & 0.524 & 0.567 & 0.518 & 0.525 & 0.501 \\
\bottomrule
\end{tabular}%
}
\caption{\textbf{Privacy by run.} DCR share and worst-case MIA AUROC for each of the three NPGC runs fit on the training split, on all structured columns and without high-cardinality label columns. A dash marks a data set with no such columns. DCR share is the median of three \texttt{mostlyai-qa} repeats. Values closer to $0.5$ indicate less leakage.}
\label{tab:mia-per-generator}
\end{table}

\textit{Privacy.}
\label{app:privacy}
All privacy metrics use only the structured columns, which NPGC generates without the LLM. Table~\ref{tab:mia-per-generator} reports DCR share and MIA for each of the three runs. Results are close across runs, except on \dsStudent, the smallest data set ($580$ rows), where MIA without the label column ranges from $0.501$ to $0.525$ and DCR share from $0.578$ to $0.612$. The high-cardinality label columns are the company for \dsComplaint; title, location, and department for \dsJobs; director, country, date added, and genres for \dsNetflix; artists, album, and track names for \dsSpotify; and the grade average for \dsStudent. Of the $81$ \texttt{mostlyai-qa} repeats ($9$ data sets, $3$ runs, $3$ repeats each), $12$ find any identical match, and in each, the share of synthetic rows identical to a holdout row is similar to the share identical to a training row (at most $0.059$ against $0.063$).

\textit{Runtime and cost details.}

\begin{table}[tbp]
\centering
\footnotesize
\begin{tabular}{lr rrr rrr}
 & & \multicolumn{3}{c}{\Gfl} & \multicolumn{3}{c}{\GPT} \\
\cmidrule(lr){3-5}\cmidrule(lr){6-8}
\textbf{Data set} & \textbf{Requests} & \textbf{Input} & \textbf{Output} & \textbf{Cost} & \textbf{Input} & \textbf{Output} & \textbf{Cost} \\ \midrule
\dsAdult      & 1{,}500 & 1.05M & 66.4K  & \$0.36 & 0.98M & 308.6K & \$0.25 \\
\dsAirbnb     & 1{,}000 & 0.79M & 37.8K  & \$0.25 & 0.73M & 202.8K & \$0.17 \\
\dsComplaint  &   500   & 0.36M & 60.7K  & \$0.18 & 0.33M & 110.9K & \$0.09 \\
\dsJobs       &   500   & 0.71M & 147.9K & \$0.40 & 0.67M & 153.4K & \$0.14 \\
\dsKick       &   500   & 0.21M & 4.1K   & \$0.06 & 0.19M & 55.9K  & \$0.05 \\
\dsNetflix    & 1{,}500 & 0.75M & 39.4K  & \$0.25 & 0.70M & 562.5K & \$0.35 \\ \midrule
\textbf{Total} & \textbf{5{,}500} & \textbf{3.87M} & \textbf{356.2K} & \textbf{\$1.50} & \textbf{3.60M} & \textbf{1{,}394.1K} & \textbf{\$1.06} \\
\bottomrule
\end{tabular}
\caption{\textbf{Hosted API usage and cost.} Observed values for the $n=500$ benchmark at standard list prices, for \Gfl with $64$ parallel requests and \GPT with $8$. Generating free text for all six data sets cost \$1.50 with \Gfl and \$1.06 with \GPT, under \$0.001 per synthetic row. \GPT made $2$ additional requests on \dsNetflix as retries; its output tokens include the hidden reasoning tokens, which are billed as output.}
\label{tab:gfl-cost}
\end{table}

\label{app:runtime_cost} Table~\ref{tab:gfl-cost} reports API usage and monetary cost of the hosted models for the $n=500$ benchmark; hardware and concurrency settings are described in Section~\ref{sec:datasets:hardware}. NIFTSy sends one request per row and free-text column, so data sets with more free-text columns need more requests. Input tokens, which include the retrieved examples, account for about $92\%$ of \Gfl's tokens but only $72\%$ of \GPT's, whose output tokens are $80\%$ hidden reasoning. \Gfl with $8$ parallel requests used nearly the same tokens as with $64$ (\$1.49). We report monetary cost only for the hosted models, because the computational cost of local \Qfourteen inference depends on hardware purchase or rental, utilization, and electricity, and is not comparable with API pricing.

The monetary cost should not be extrapolated directly to data sets with more or longer free-text fields. Table~\ref{tab:q14-tokens} reports \Qfourteen token usage on the same benchmark, $3.92$ million input and $276.9$ thousand output tokens in total. Input counts are close to those of \Gfl on every data set; output counts are lower on \dsJobs and \dsAdult, where \Qfourteen writes shorter text.

The judge stage uses a fixed $128$ real and $128$ synthetic examples per evaluation, so its monetary cost does not grow with data set size. For each data set and generator, the column-level and whole-row evaluations used about $300{,}000$ to $850{,}000$ tokens with \Pro, $320{,}000$ to $700{,}000$ with \Gfl, and $140{,}000$ to $360{,}000$ with \GPT, mostly reasoning tokens, compared with $80{,}000$ to $220{,}000$ with \Qfourteen, which does not reason. The monetary cost of generation, in contrast, grows with the number of synthetic rows and free-text columns, so generation dominates API usage on large data sets and the judge stage on small ones.

\begin{table}[tbp]
\centering
\footnotesize
\begin{tabular}{lrr}
\toprule
\textbf{Data set} & \textbf{Input tokens} & \textbf{Output tokens} \\ \midrule
\dsAdult      & 1.04M & 53.5K \\
\dsAirbnb     & 0.81M & 35.5K \\
\dsComplaint  & 0.36M & 58.3K \\
\dsJobs       & 0.71M & 91.2K \\
\dsKick       & 0.22M &  3.8K \\
\dsNetflix    & 0.79M & 34.6K \\
\bottomrule
\end{tabular}
\caption{\textbf{\Qfourteen token usage.} Observed values for the $n=500$ benchmark. Input counts are close to those of \Gfl on every data set; output counts are lower on \dsJobs and \dsAdult.}
\label{tab:q14-tokens}
\end{table} 

For a data set with $n_{\mathrm{train}}=16{,}000$ and one free-text column, a complete experiment with \Gfl generation and all four judges took about $3$--$5$ hours: under one hour for NPGC on CPU, $1$--$3$ hours for free-text generation, and $1$--$2$ hours for metrics and judges. Data sets with fewer than $3{,}000$ training rows generally finished in under one hour. In the $n=500$ benchmark, \Qfourteen took about $13$ times as long as \Gfl with $64$ parallel requests and $1.6$ times as long as with $8$ (Table~\ref{tab:runtime}). Unlike the hosted models, local \Qfourteen generation also uses a repetition penalty of $1.1$, which makes the LLM less likely to repeat words. The \Qseven baseline needed an additional $30$ to $90$ minutes of fine-tuning per data set.

\vskip 0.2in
\bibliography{strings,ref}

\end{document}